\documentclass[twocolumn,final]{elsarticle}
\usepackage{medima}
\makeatletter
\def\@journalheader{Medical Image Analysis 89 (2023) 102911}
\makeatother
\verso{X. Li et al.}
\usepackage{framed,multirow}
\usepackage{subfigure}
\usepackage{graphicx}
\usepackage{textcomp}
\usepackage{subfigure}
\usepackage{blindtext}
\usepackage{algorithm,algorithmic}
\usepackage[namelimits]{amsmath} %数学公式
\usepackage{amssymb}             %数学公式
\usepackage{amsfonts}            %数学字体
\usepackage{XCharter}
\usepackage[charter,vvarbb]{newtxmath}
\usepackage{mathrsfs}            %数学花体
\usepackage{ragged2e}
\usepackage{xcolor}
\usepackage[font=footnotesize,labelfont=bf,labelsep=period]{caption}
\usepackage{lineno}
\usepackage{rotating}
\usepackage{pdflscape}
\usepackage{booktabs}
\usepackage{adjustbox}
\usepackage{multirow}
\definecolor{necrosis}{rgb}{0.502,0.682,0.502}
\definecolor{edema}{rgb}{0.745,0.651,0.412}
\definecolor{enhancing tumor}{rgb}{0.435,0.722,0.824}
\newcommand\ColorSquare[1]{{\color{#1}\rule{2mm}{2mm}}}
\usepackage{soul}
\usepackage{microtype}
\usepackage[colorlinks=true,linkcolor=blue,citecolor=teal,urlcolor=blue]{hyperref}
\usepackage{xurl}
\journal{Medical Image Analysis}

\begin{document}

\year=2023
\makeatletter
\renewcommand\normalsize{\@setfontsize\normalsize{8}{10.32}}
\renewcommand\small{\@setfontsize\small{7.2}{9.1}}
\renewcommand\footnotesize{\@setfontsize\footnotesize{6.38}{8.0}}
\renewcommand\scriptsize{\@setfontsize\scriptsize{5.6}{6.8}}
\renewcommand\large{\@setfontsize\large{10.56}{13.0}}
\renewcommand\Large{\@setfontsize\Large{13.45}{16.1}}
\renewcommand\LARGE{\@setfontsize\LARGE{15.0}{18.0}}
\makeatother
\normalsize

\begin{frontmatter}

\title{Curriculum label distribution learning for imbalanced medical image segmentation}

\author[mymainaddress]{Xiangyu Li}

\author[mymainaddress]{Gongning Luo\corref{corr}}
\ead{luogongning@hit.edu.cn}
%\author[mymainaddress]{Gongning Luo\corref{mycorrespondingauthor}}
%\ead{luogongning@hit.edu.cn}

\author[mysecondaddress]{Wei Wang\corref{corr}}
\ead{wangwei2019@hit.edu.cn}
\author[mymainaddress]{Kuanquan Wang}
%\author[mymainaddress]{Kuanquan Wang\corref{mycorrespondingauthor}}
%\ead{wangkq@hit.edu.cn}

\author[mythirdaddress]{Shuo Li\corref{corr}}
\ead{slishuo@gmail.com}
%\ead{slishuo@gmail.com}
%\author[mymainaddress]{Shuo Li\corref{mycorrespondingauthor}}
%\cortext[mycorrespondingauthor2]{Corresponding author}

%\address[mymainaddress]{Biocomputing Research Center, School of Computer Science and Technology, Harbin Institute of Technology, Harbin, China.}
%\address[threeaddress]{The Department of Medical Imaging, Western University,
%London, Canada.}

\address[mymainaddress]{School of Computer Science and Technology, Harbin Institute of Technology, Harbin, China.}
\address[mysecondaddress]{School of Computer Science and Technology, Harbin Institute of Technology, Shenzhen, China.}
\address[mythirdaddress]{Department of Biomedical Engineering, Case Western Reserve University, Cleveland, OH 44106 USA}
\cortext[corr]{Corresponding authors.}

\begin{abstract}
Label distribution learning (LDL) has the potential to resolve boundary ambiguity in semantic segmentation tasks. However, existing LDL-based segmentation methods suffer from severe label distribution imbalance: the ambiguous label distributions contain a small fraction of the data, while the unambiguous label distributions occupy the majority of the data. The imbalanced label distributions induce model-biased distribution learning and make it challenging to accurately predict ambiguous pixels. In this paper, we propose a curriculum label distribution learning (CLDL) framework to address the above data imbalance problem by performing a novel task-oriented curriculum learning strategy. Firstly, the region label distribution learning (R-LDL) is proposed to construct more balanced label distributions and improves the imbalanced model learning. Secondly, a novel learning curriculum (TCL) is proposed to enable easy-to-hard learning in LDL-based segmentation by decomposing the segmentation task into multiple label distribution estimation tasks. Thirdly, the prior perceiving module (PPM) is proposed to effectively connect easy and hard learning stages based on the priors generated from easier stages. Benefiting from the balanced label distribution construction and prior perception, the proposed CLDL effectively conducts a curriculum learning-based LDL and significantly improves the imbalanced learning. We evaluated the proposed CLDL using the publicly available BRATS2018 and MM-WHS2017 datasets. The experimental results demonstrate that our method significantly improves different segmentation metrics compared to many state-of-the-art methods. The code will be available\footnote{https://github.com/PerceptionComputingLab/CLDL}. 
\end{abstract}


\end{frontmatter}

\section{Introduction}
\label{sec:introduction}
Label distribution learning (LDL) \cite{geng2016label} is a novel machine learning paradigm that has the potential to solve the boundary ambiguity problem in semantic segmentation tasks. The LDL-based segmentation effectively utilizes the label ambiguity information by encoding the ambiguity in a label distribution and significantly improves the performance in many segmentation tasks \cite{gao2017deep, zhou2022superpixel, wu2019label}.

\begin{figure*}[]
	\centering
	\includegraphics[height=13.8cm,width=16cm]{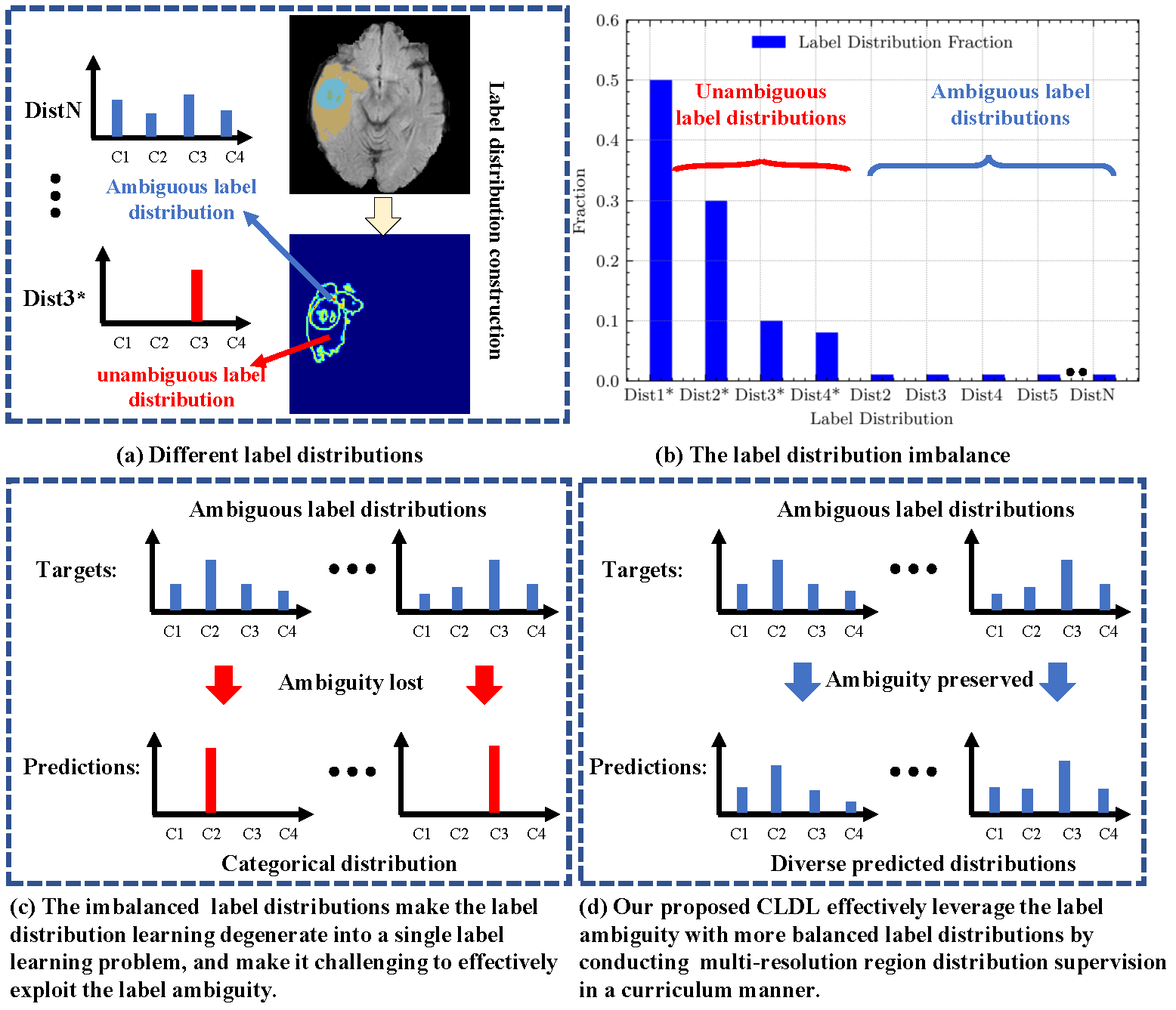}
	\caption[]{The label distribution imbalance issue of existing LDL-based segmentation methods and the advantages of our CLDL that effectively alleviate the imbalance problem and preserves the label ambiguity (Take brain tumor segmentation as an example).\textbf{(a)} denotes two different kinds of label distributions: ambiguous label distribution (boundary pixels) and unambiguous label distribution (non-boundary pixels); ${Ci},i=1,2,3,4$ means four different classes \textbf{(b)} The label distribution imbalance problem: the unambiguous label distribution contains the majority of the pixels while the ambiguous label distribution only contains a small fraction. ${Dist_i*}$ is the label distribution with only class $Ci$; $Dist_j$ denotes an ambiguous label distribution with multiple classes, $N\in\mathbb{N}$. \textbf{(c)} The imbalanced  label distributions make the label distribution learning degenerate into a single label learning problem \textbf{(d)} Our proposed CLDL effectively leverage the label ambiguity with more balanced label distribution by alleviating the label distribution imbalance problem.}
	\label{fig:idea_intro} 
\end{figure*}

However, existing LDL-based segmentation methods suffer from severe label distribution imbalance due to the drawbacks of the constructed label distributions (Fig.\ref{fig:idea_intro}). The ambiguous pixels with diverse label distributions usually contain a small fraction of the data, while the unambiguous pixels with relatively fixed label distributions (e.g., categorical distribution) occupy the majority of the data. (Fig.\ref{fig:idea_intro}(b)). The imbalanced label distributions induce model-biased distribution learning towards fixed label distributions. The trained models are prone to be over-fitted to the categorical distribution while under-fitted to other ambiguous label distributions, which makes the LDL-based segmentation degenerate into single-label learning (SLL) problem and makes it challenging to predict ambiguous pixels.

Curriculum learning \cite{bengio2009curriculum} is widely used to address the data imbalance issue in different computer vision tasks \cite{wang2019dynamic, jesson2017cased, Guo_2018_ECCV, zhao2022diagnosing}. It addresses the data imbalance by adaptively re-weighting samples from different classes and training the model from imbalanced to balanced and from easy to hard  \cite{wang2019dynamic,zhao2020egdcl}. The curriculum learning strategy has significantly alleviated the data imbalance problem and achieved superior performance in many different medical image analysis tasks. \cite{zhao2022diagnosing,zhao2020egdcl,burduja2021unsupervised,liu2021style,wei2021learn}.

However, directly applying curriculum learning to resolve the label distribution imbalance problem in the LDL-based segmentation task is challenging due to \textbf{(1) Difficult to define easy and hard samples in LDL-based segmentation tasks.} Each sample of segmentation label contains both unambiguous (easy) and ambiguous (hard) pixels owing to the label distribution construction process. The mixed easy and hard pixels in each sample make it challenging to distinguish between easy and hard samples. 
\textbf{(2) The overwhelming output label space exacerbates the imbalance of label distributions.} For LDL-based segmentation tasks, the label distribution construction dramatically increases the output label space. For an original label space of $u$, the converted output space of label distributions would reach $\mathbb{R}^{u}$. The overwhelming output space exacerbates the label distribution imbalance and further makes the curriculum learning process difficult to optimize. 
\textbf{(3) Lacking connections between different learning stages.} Existing curriculum learning only promotes the training process by arranging the training order while ignoring the connections between different learning stages. Hence, existing curriculum learning cannot effectively capture the prior information from earlier stages, leading to isolated feature learning.

In this work, we propose a curriculum label distribution learning framework (CLDL, Fig.\ref{fig:CLDL}) to address the label distribution imbalance issue in LDL-based segmentation tasks. The proposed CLDL innovatively performs a novel task-oriented curriculum learning strategy (learning from easy to hard tasks) to mitigate the label distribution imbalance. Firstly, a region label distribution learning (R-LDL) is proposed to effectively decrease the output space of the label distributions and perform more balanced model learning. The proposed R-LDL effectively constructs label distributions by performing region-wise frequency statistics and optimizes the model by minimizing the region distribution discrepancies, which dramatically decrease the output space and improve the imbalanced learning. Secondly, a novel task-oriented learning curriculum (TCL) is designed to enable easy-to-hard learning in LDL-based segmentation by decomposing the segmentation task into multiple label distribution estimation tasks. Thirdly, a prior perceiving module (PPM) is developed to effectively connect easy and hard learning stages by exploiting the regional distribution and boundary priors from the easy stage in the feature learning and guide the learning of harder stages. The proposed PPM makes features in different stages interact with each other, and knowledge learned from the easier stage can be effectively transferred to the harder stage, hence significantly improving the imbalanced learning.

The main contributions of our work are demonstrated as follows:
\begin{itemize}
	\item For the best of our knowledge, we are the first to solve the label distribution imbalance problem in LDL-based segmentation tasks.
	\item Our R-LDL provides a new method to effectively construct more balanced label distributions and improves the imbalanced model learning in LDL-based segmentation.
	\item Our TCL designs a novel learning curriculum that enables the easy-to-hard learning paradigm in LDL-based segmentation by decomposing the segmentation task into multiple label distribution estimation tasks with different difficulties.
	\item Our PPM is the first to effectively connect easy and hard learning stages in curriculum learning by reinforcing the features of harder stages based on the regional distribution and boundary priors generated from the easier stage.
	%	\item Experimental results on both BraTS2018 and MM-WHS2017 validation sets demonstrate that our proposed method achieved superior performance compared to many state-of-the-art techniques.
\end{itemize}
\section{Related Works}
\subsection{Image Segmentation Via Label Distribution Learning }\label{subsec:ldl_intro}
Label distribution learning (LDL) is a novel machine learning paradigm proposed to leverage label ambiguity. As a pioneering work, Geng et al. proposed label distribution learning to deal with the label ambiguity problem in both single-label learning (SLL) and multi-label learning (MLL) frameworks \cite{geng2016label}. The LDL has the potential to solve the boundary ambiguity problem in semantic segmentation tasks, and has significantly improved the performance in many different segmentation tasks. Gao et al. first introduced the LDL paradigm into image segmentation tasks by converting discrete labels to pixel-wise label distributions and then minimizing the KL-divergence loss between the predicted and target distributions  \cite{gao2017deep}. Similarly, Wu et al. proposed a deep label distribution learning model in breast tumor segmentation by first learning an ambiguous label map and further performing a label distribution learning embedded active contour model \cite{wu2019label}. Zhou et al.  converted the one-hot segmentation labels of dermoscopy images to many soft probability distributions with superpixel segmentation results, and performed label distribution learning to enhance the segmentation of boundary regions \cite{zhou2022superpixel}.

The above LDL-based segmentation frameworks effectively improve the performance. However, existing label distribution learning paradigms ignore the label distribution imbalance problem induced by the label distribution construction in LDL-based segmentation; it restricts further improvements of the segmentation results. In this work, for the first time, we propose a CLDL framework to solve the label distribution imbalance in LDL-based segmentation with a novel curriculum learning method. The proposed CLDL promotes more balanced distribution learning and achieves superior segmentation performance.
\subsection{Curriculum learning for Imbalanced Data Learning}
The idea of curriculum learning was first proposed by Bengio et al. \cite{bengio2009curriculum}. It mimics the easy-to-hard learning paradigm of humans, which has been proved to dramatically improve the performance in many different machine learning tasks \cite{liu2021style, yuan2022easy, zhang2019curriculum, sakaridis2019guided, gong2016multi}. Moreover, curriculum learning has been proven effective for imbalanced data learning in many different tasks. Wang et al. adaptively adjusted the sampling strategy and loss weight by applying a dynamic curriculum learning method \cite{wang2019dynamic}. Their framework dynamically makes the model learn from imbalance to balance and achieves superior human attribute analysis results. Zhao et al. proposed a dual-curriculum strategy by adaptively re-weighting the imbalanced data in the feature space to deal with the class imbalance and rare cases in glaucoma diagnosis \cite{zhao2022diagnosing}. Jesson et al. proposed a curriculum adaptive sampling (CASED) to deal with the extreme data imbalance in lung nodule detection \cite{jesson2017cased}. The CASED effectively combined adaptive sampling and curriculum learning and dramatically alleviated the data imbalance problem. Feng et al. performed a pseudo labeling curriculum strategy to progressively label all unlabeled data, which effectively resolved the class-imbalance issue in semi-supervised semantic segmentation tasks and achieved class-balanced curriculum learning \cite{feng2022dmt}. 

Existing curriculum learning methods mainly resolve the imbalanced data learning by improving the sampling strategy or re-weighting samples with easy and hard instances. It would be challenging to perform such a learning paradigm in LDL-based segmentation because of the difficulties in distinguishing easy and hard samples. The proposed CLDL makes it possible for such cases with a novel task-oriented curriculum learning strategy by effectively decomposing the segmentation task into multiple label distribution estimation tasks. 

\subsection{Attention Mechanism for Better Feature Learning}\label{subsec:attention}
The attention mechanism is a widely used strategy in computer vision tasks \cite{fu2019dual, wang2017residual,li2018tell}. The purpose of the attention mechanism is to highlight important information and suppress irrelevant information. The spatial transformer network (STN) \cite{jaderberg2015spatial} proposed a hard attention model which selected and reshaped important regions in feature maps to simplify inference. Wang et al. proposed a residual attention learning method to refine the feature maps by adding soft weights to feature maps with residual units \cite{wang2017residual}. The SE-Net \cite{hu2018squeeze} proposed a novel block named 'SE-block', which calculated the response of all voxels in each channel and recalibrated each channel with a single weight.

Recently, the attention mechanism has been further performed in medical image segmentation tasks. Zhou et al. proposed a cross-task guided attention(CGA) module to adaptively recalibrate channel-wise feature responses based on the category-specific statistics in brain tumor segmentation \cite{zhou2020one}. Sinha et al. proposed a multi-scale attention framework for medical image segmentation \cite{sinha2020multi}. They combined different levels of semantic information and attention modules to take advantage of the contextual information and utilized a guided refinement module to make the network focus on the saliency regions and filter noisy regions. Similarly, Oktay et al. proposed an attention gate (AGs) model to segment medical images, which removed the irrelevant regions of the image and only focused on the most important features for the specific task \cite{oktay2018attention}. The above attention mechanisms infer attentions only based on the feature maps, and the attentions are calculated implicitly. 

Unlike existing methods that only use the feature maps to infer attention, in the proposed PPM module, we further take advantage of the prior information (boundary prior and region distribution prior) extracted from the network to guide the learning of both boundary attention and category-specific channel attention in an explicit manner. By making use of the priors and explicitly inferring attention based on them, the proposed PPM effectively captures the boundary and category-specific features, and further improves the segmentation performance. 

\section{Proposed Method}\label{sec:CLDL}
\subsection{Overview}
\begin{figure*}
	\centering
	\includegraphics[height=7.338cm,width=16cm]{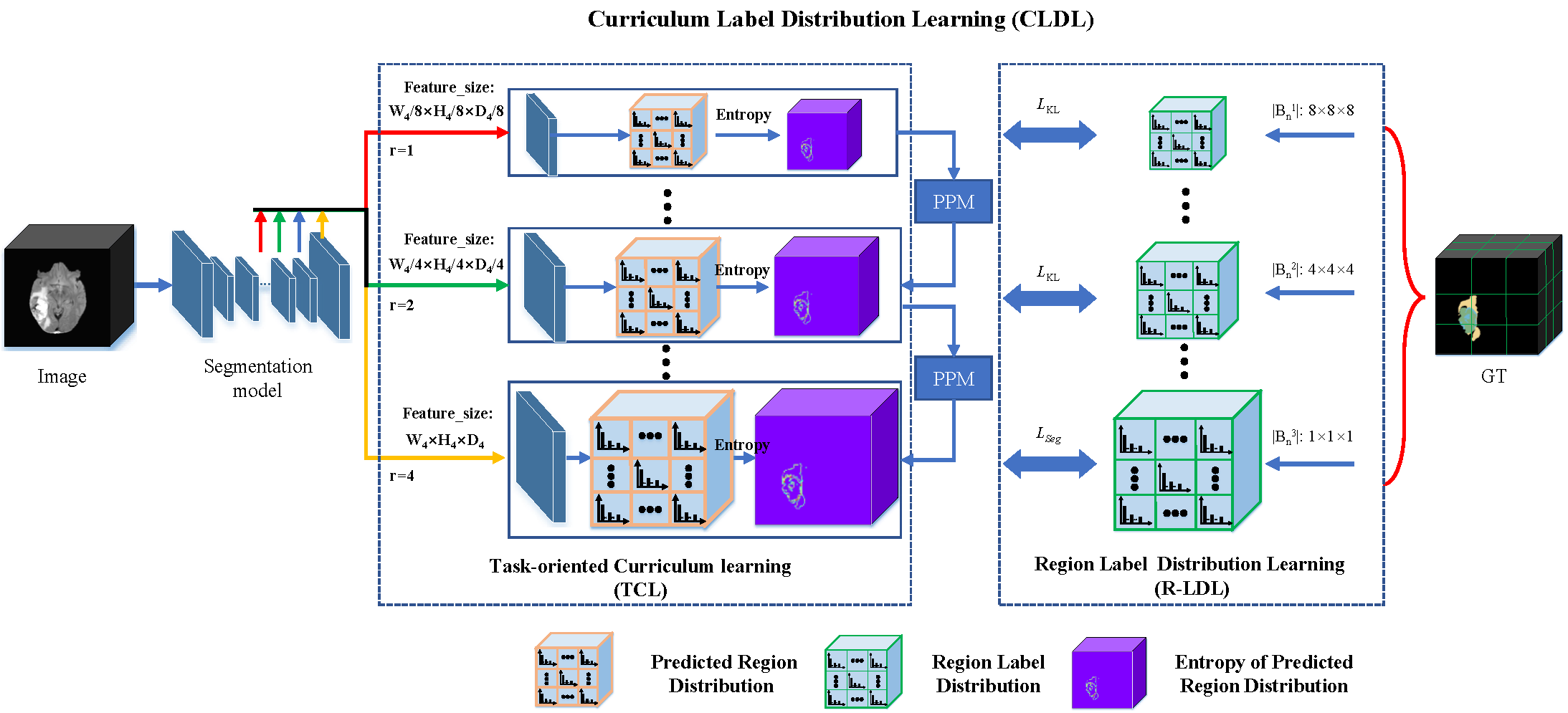}
	\caption[]{The proposed curriculum label distribution learning (CLDL) innovatively conducts a novel task-oriented curriculum learning framework, which significantly mitigates the label distribution imbalance and achieves superior performance in LDL-based segmentation task. The proposed CLDL consists of three parts:
		\textbf{region label distribution learning (R-LDL)} constructs more balanced label distributions and effectively leverages the label distribution discrepancies to improve the imbalanced model learning,
		\textbf{task-oriented curriculum learning (TCL)} designs a novel learning curriculum to enable the easy-to-hard learning in LDL-based segmentation,
		\textbf{prior perceiving module (PPM)} reinforces features of harder tasks based on the priors extracted from easier task to effectively connects easy and hard learning stages in curriculum learning. $W_4 \times H_4 \times D_4$ is the size of original image.} 
	\label{fig:CLDL}
\end{figure*}

The proposed curriculum label distribution learning (CLDL, Fig.\ref{fig:CLDL}) innovatively conducts a novel task-oriented curriculum learning framework, which significantly mitigates the label distribution imbalance problem and achieves superior performance in LDL-based segmentation . Specifically, the proposed R-LDL (Sec.\ref{sec:R-LDL}) provides a new method to effectively construct more balanced label distributions and improves the imbalanced model learning in LDL-based segmentation. In addition, a novel learning curriculum (TCL, Sec.\ref{sec:tlc}) is proposed to enable easy-to-hard learning in LDL-based segmentation by decomposing the segmentation task into multiple label distribution estimation tasks. Moreover, our proposed PPM (Sec.\ref{sec:ppm}) is the first to effectively connect easy and hard learning stages in curriculum learning by reinforcing the features of harder stages based on the priors generated from easier stages. Benefiting from the prior knowledge learned from the easier stages, the proposed PPM effectively guides the learning of harder stages and significantly improves the imbalanced learning.
\subsection{Region Label Distribution Learning Improves Imbalanced Model Learning}\label{sec:R-LDL}
The proposed R-LDL (Fig. \ref{fig:R-LDL}) effectively improves the imbalanced model learning by innovatively constructing more balanced label distributions and leveraging the discrepancies between predicted and GT region distributions. It consists of two major components:
\begin{figure}
	\centering
	\includegraphics[height=7.435cm,width=8.8cm]{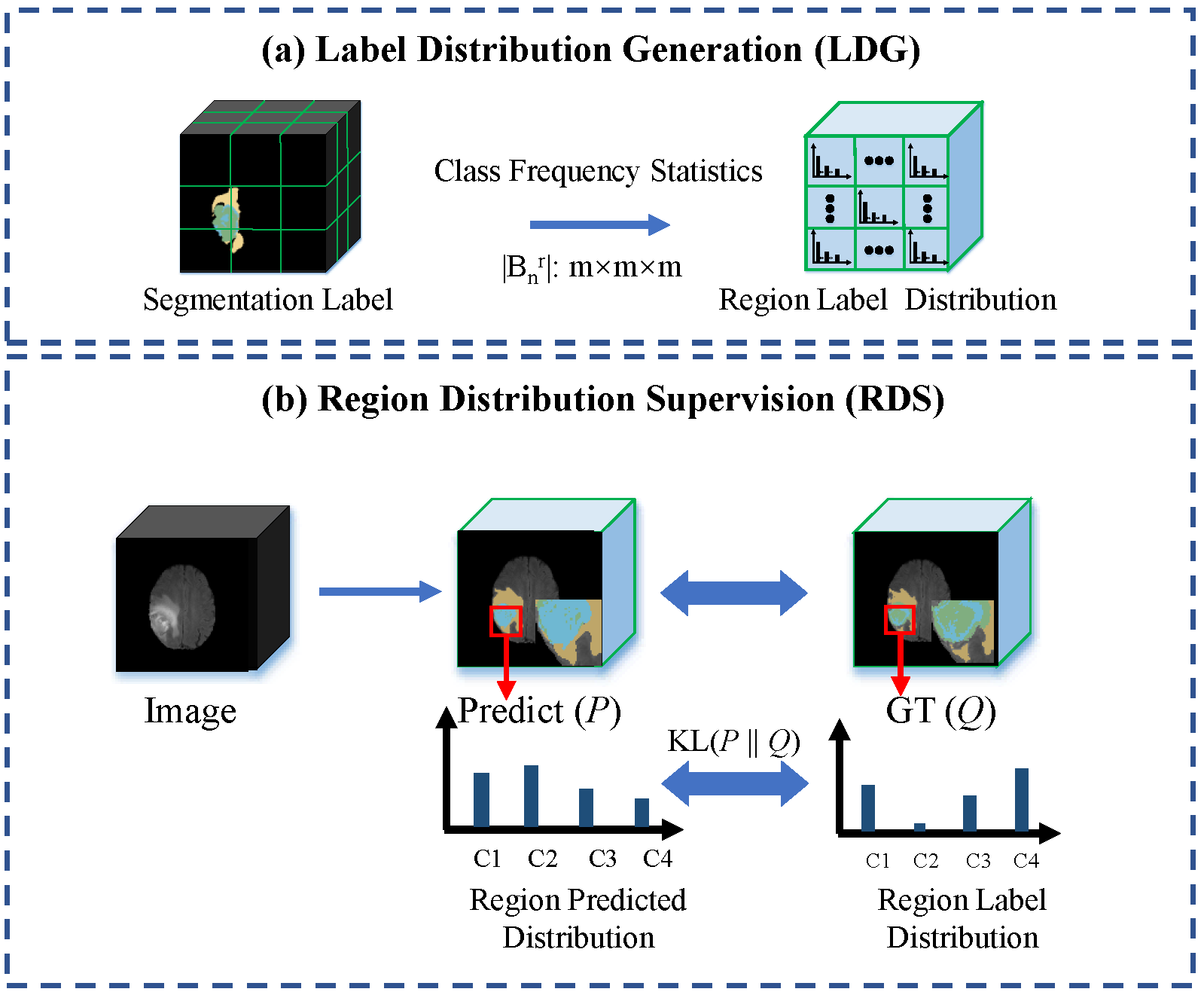}
	\caption[]{The region label distribution learning (R-LDL) effectively improves the imbalanced model learning with a novel label distribution construction method and an  effective model supervision strategy. (a) A novel label distribution construction method that calculates the class frequency statistics of different regions in segmentation labels is proposed to decrease the output label space and generate more balanced label distributions. $m\times m \times m$ denotes the region size. (b) The proposed RDS effectively improves the imbalanced model learning by minimizing the discrepancies between predicted and GT region label distributions with KL divergence loss.} 
	\label{fig:R-LDL}
\end{figure}  
\subsubsection{Label Distribution Generation (LDG)}\label{subsec:LDG} The proposed LDG (Fig. \ref{fig:R-LDL} (a)) provides a novel strategy to construct more balanced label distributions by leveraging region-wise frequency statistics in segmentation labels. In fact, existing LDL-based segmentation methods cannot obtain the ground-truth label distributions. Instead, they usually construct label distributions based on the available label information (a.k.a, segmentation label) by applying a Gaussian filter to the label maps \cite{gao2017deep} or constructing soft labels via distance mapping with segmentation labels  \cite{zhou2022superpixel}. The above label distribution construction process leads to overwhelming output space for the distribution learning and further cause the severe label distribution imbalance. In this work, we construct region-wise label distributions to address the above issue. For a given segmentation label map, we first split the label volume into multiple blocks with a given block size ($m\times m \times m$). Then we calculate the label frequency statistics in each block, and finally obtain a label distribution map $\mathcal{T} \in \mathbb{R}^{Nc\times W\times H \times D}$ for all blocks, $Nc$ is the number of classes, $W$, $H$, $D$ represent the width, height, and depth of the label distribution map, respectively. Specifically,  
the calculated frequency of class $c$ for a single block $B_{n}$ would be:
\begin{linenomath}
\begin{equation}
\mathcal{T}^{n}\left(c\right)=\frac{1}{\left|B_{n}\right|} \sum_{(s, t, o) \in B_{n}} \delta\left(y_{sto}=c\right)
\end{equation}
\end{linenomath}
where $y_{sto}$ is the class label at $\left(s,t,o\right)$. $c\in\left[0, Nc-1\right]$ is the class label; $B_{n}$ denotes the $n$-th block in the original label volume. Furthermore, we combined the frequency of labels for all classes, which constituted a label distribution with $\sum_{c}\mathcal{T}^{n}\left(c\right)=1$. Compared to the output space of existing LDL-based segmentation methods which would reach $\mathbb{R}^{Nc}$, the output space of our constructed region-wise label distributions would not exceed $Nc^{m\times m \times m}$. Hence, 
the proposed LDG dramatically reduces the output label space, and further achieves more balanced label distributions.
\subsubsection{Region Distribution Supervision (RDS)}\label{subsec:RDS}
The proposed RDS (Fig. \ref{fig:R-LDL} (b)) effectively improves the imbalanced model learning by innovatively exploiting the discrepancies between predicted and GT region class distributions. Existing LDL-based methods train the model by sparsely exploring pixel-wise label distribution discrepancy, making it hard to learn an unbiased model because of the highly imbalanced label distributions. The proposed RDS effectively exploits the structured labels with region label distributions, which produces more balanced label distributions and provides strong region-level label constraints. Therefore, the model is forced to learn more balanced features, and the training process is better supervised. Specifically, given a predicted region distribution map $\mathcal{P}(i,j,k)$ from the model outputs and the corresponding region label distribution map, we then supervise the model learning by minimizing the average Kullback-Leibler (KL) divergence between these two distribution maps:
\begin{linenomath}
\begin{equation}
%\begin{split}
\mathcal{L}_{K L}\left(\mathcal{P}, \mathcal{T}\right)=\frac{1}{M}\sum_{i=1}^{W} \sum_{j=1}^{H}\sum_{k=1}^{D}\left(\mathcal{D}_{K L}\left(\mathcal{P}(i,j,k)\| \mathcal{T}(i,j,k)\right)\right)
%\end{split}
\end{equation}
\end{linenomath}
where $M$ denotes total number of the blocks, which is equal to $W\times H \times D$. $\mathcal{T}(i,j,k)$ is the GT region class distribution at $(i,j,k)$. 

Moreover, the proposed RDS provides novel insight to enhance the learning of ambiguous regions by effectively extracting boundary priors in the network. It is worth noting that the region distribution map represents the relative proportions of different classes in the local regions. Therefore, if a block is located at the boundary of different classes (more ambiguous), the label distribution would be diverse. However, if it is located in the non-boundary areas (less ambiguous), the label distribution of that region is deterministic, and it always follows a categorical distribution. This observation proves that the region distribution is more certain for non-boundary blocks compared to those located at boundary areas. Therefore, we can locate the ambiguous regions with those region distribution maps by evaluating the uncertainty of different blocks. Considering that the entropy in information theory is a widely adopted uncertainty metric, we then utilized entropy to model the uncertainty of region distributions and further take it as a reliable indicator of the ambiguous boundaries:
\begin{linenomath}
\begin{equation}
\mathcal{B}\left(i,j,k\right)= -\sum_{c=0}^{Nc-1}\mathcal{P}\left(c,i,j,k\right)log\mathcal{P}\left(c,i,j,k\right)
\end{equation}
\end{linenomath}
where $\mathcal{B}\left(i,j,k\right)$ is the block-wise entropy at position $\left(i,j,k\right)$. Large entropy values denote the ambiguous regions while smaller values represent the unambiguous regions. By directly modeling the ambiguous boundary information with the entropy of predicted distribution, the proposed method successfully captured the boundary priors, and further enhanced the segmentation of ambiguous areas by effectively exploiting the boundary priors (sec. \ref{sec:ppm}).
\begin{figure}
	\centering
	\includegraphics[height=7.499cm,width=8.8cm]{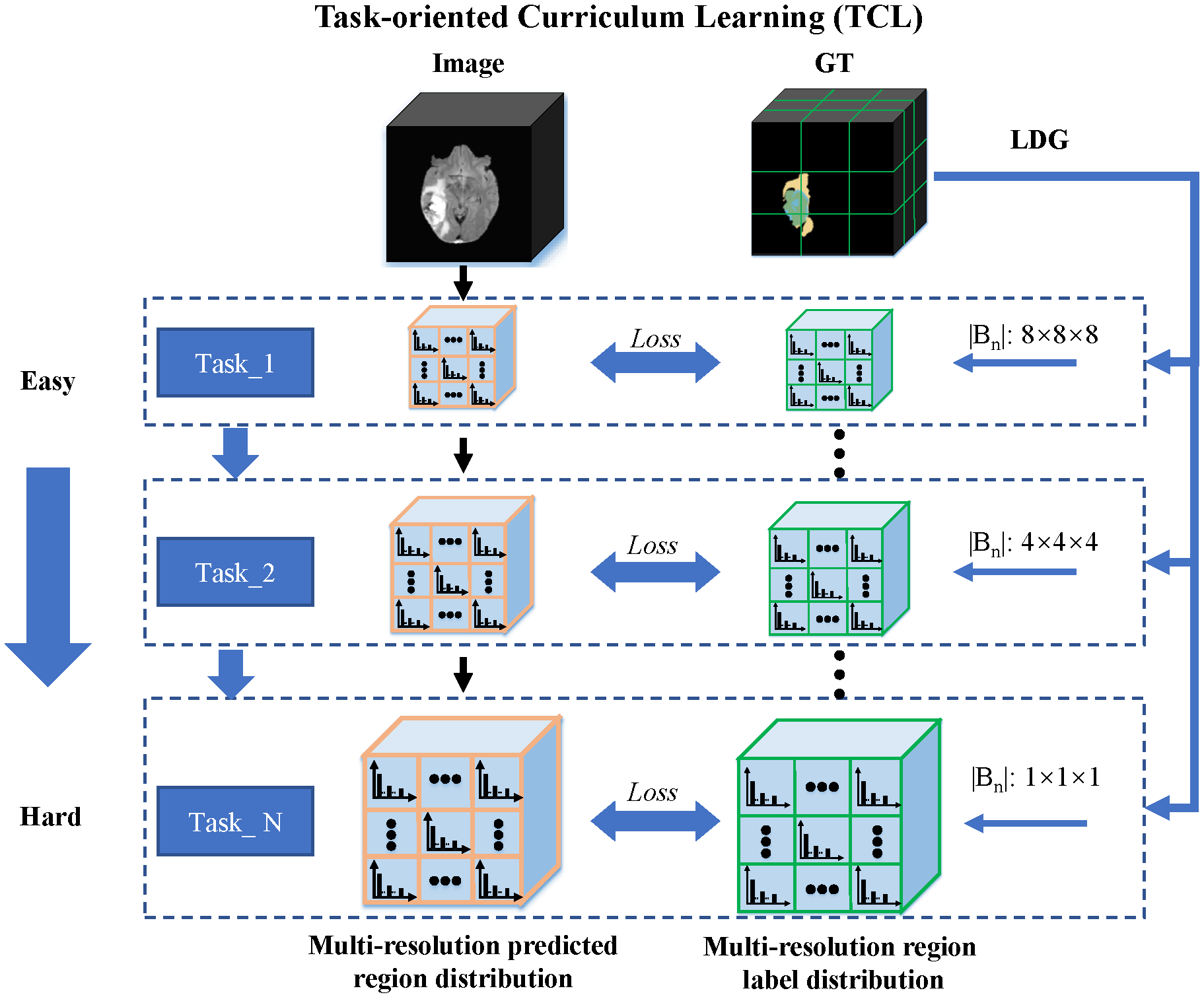}
	\caption[]{The proposed TCL designs a novel learning curriculum which enables the easy-to-hard learning in LDL-based segmentation. The proposed TCL decomposes the segmentation task into multiple region distribution estimation tasks, and arranges them according to the level of details extracted from the task. The above tasks are ordered with increasing difficulty based on the detail levels.} 
	\label{fig:tlc}
\end{figure}  
The region-wise distribution supervision effectively captures the boundary priors and significantly improves the imbalanced model learning.
\subsection{Task-oriented Curriculum Enables Easy-to-hard Learning}\label{sec:tlc}
The proposed TCL designs a novel task-oriented learning curriculum (Fig. \ref{fig:tlc}) which enables the easy-to-hard learning in LDL-based segmentation tasks. In fact, curriculum learning was originally proposed by \cite{bengio2009curriculum}, and was recently applied to solve the data imbalance issue. One of the key steps in curriculum learning is to design an appropriate learning curriculum for the specific task. Existing methods that perform curriculum learning to resolve data imbalance usually construct the curriculum by ordering the training samples from easy to hard. However, the data-oriented curriculum strategy becomes challenging to deal with the label distribution imbalance issue in LDL-based segmentation because of the difficulties in distinguishing between easy and hard samples. Hence, our goal is to design an easy-to-hard learning curriculum that is tailed for the LDL-based segmentation task and apply the curriculum in model training. 

In this work, a novel learning curriculum is designed by effectively decomposing the segmentation task into multiple label distribution estimation tasks. Specifically, we first construct multi-resolution region label distributions based on the proposed LDG (Sec. \ref{subsec:LDG}) with different block sizes ($m=1,2,4,8$). Furthermore, we design multiple tasks which predict region distributions at different resolutions by leveraging the discrepancies between predicted and GT region distributions (RDS, sec. \ref{subsec:RDS}). The predicted and GT label distribution at a specific resolution represents a different level of details in the predicted probability map and original label map, respectively. The estimation of label distributions with different details provides a natural way to define the difficulty of distinct tasks, giving a straightforward rule for creating a learning curriculum. Therefore, we arrange different tasks according to the level of details extracted from the task, which are ordered with increasing difficulty. The proposed TCL enables easy-to-hard learning in LDL-based segmentation and significantly improves the model learning.
%It is worth noting that the proposed TCL is rather flexible and can be easily embedded into existing encoder-decoder segmentation networks (e.g.,3D UNet). A simple implementation based on the 3D UNet architecture is illustrated in the appendix (Fig. \ref{fig:CLDL}). 

\subsection{Prior Perceiving Module Improves the Connections Between Learning Stages}\label{sec:ppm}
\begin{figure}
	\centering
	\includegraphics[height=5.759cm,width=8.8cm]{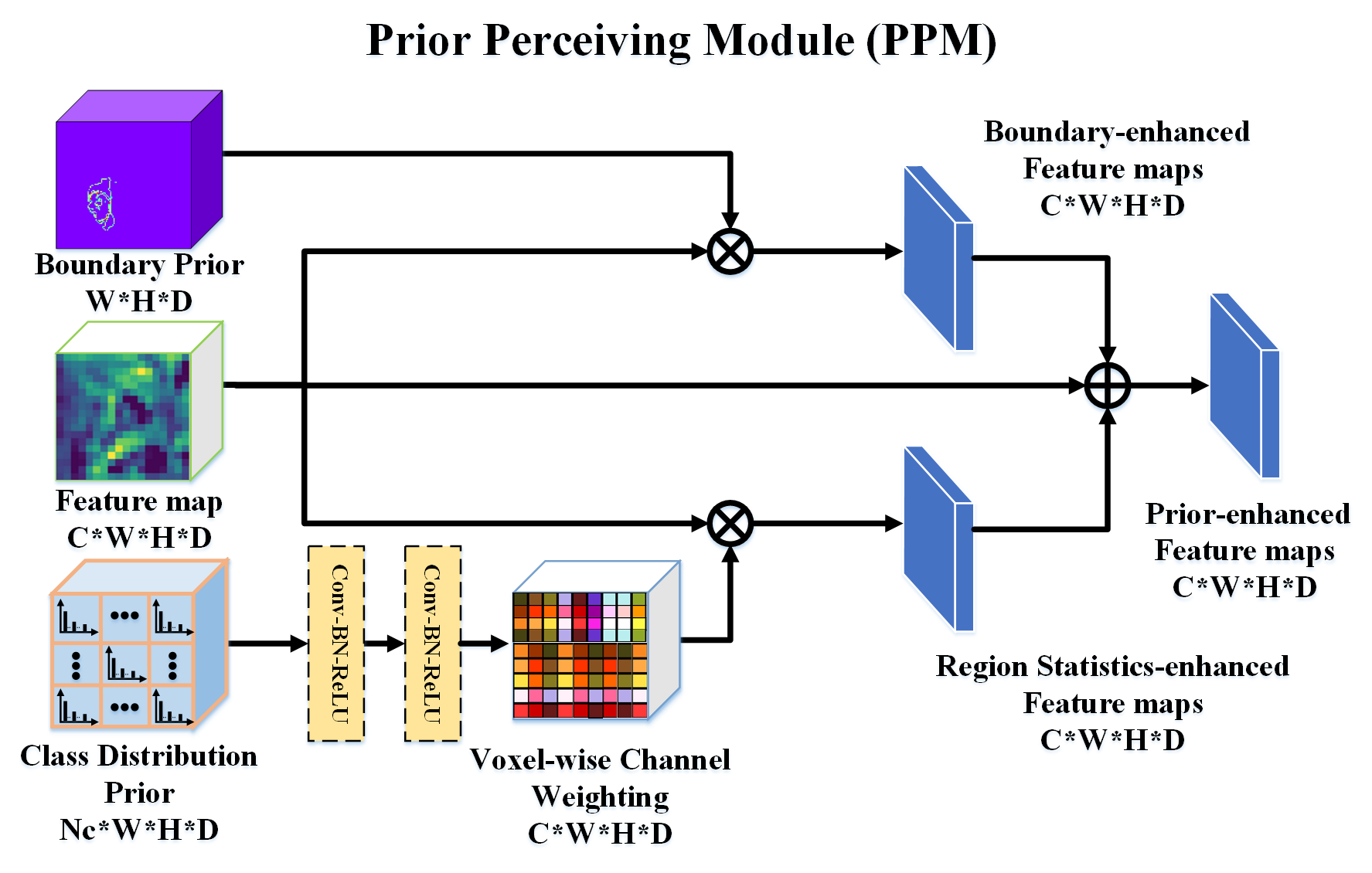}
	\caption[]{The proposed PPM is the first to effectively connects easy and hard stages in curriculum learning by reinforcing the features of hard stages with the priors extracted from easier stages. By fully exploiting the region distribution and boundary prior, the PPM makes the model focus on ambiguous regions and significantly improves the imbalanced learning.} 
	\label{fig:PPM}
\end{figure}

The proposed PPM (Fig.\ref{fig:PPM}) is the first work to effectively connect easy and hard learning stages in curriculum learning by reinforcing the features of harder tasks with a novel explicit attention mechanism. Unlike existing attention mechanisms which implicitly infer attention weights based on the generated features \cite{zhou2020one,sinha2020multi, oktay2018attention}, the proposed explicit attention takes the prior information (boundary prior and region distribution prior) learned from the Region Distribution Supervision (RDS, Sec.\ref{subsec:RDS}) as the explicit attention weights and performs element-wise multiplication for attention weights and the generated features to obtain the attention-enhanced features. We finally combine the attention-enhanced and original features to further enhance the distribution learning.

Let $F^{r} \in \mathbb{R}^{C_{r} \times W_{r} \times H_{r} \times D_{r}}$ denote the feature maps at stage $r$ (Fig. \ref{fig:CLDL}). They are originated from the features in each level of the decoder in the segmentation model. Specifically, the features after the first up-sampling layers in the decoder are directly used as the input feature in stage r=1. For features after the 2,3 and 4 up-sampling layers, they are incorporated with the features reinforced in the PPM of the former stage (Up-sampling to keep it consistent with the size of the features from the segmentation model) to further enhance the feature representations, and are then taken as the input features in the specific stages r=2,3,4:
\begin{linenomath}
\begin{equation}
	F^{r} = Concat(F^{r}_{Seg}, Upsampling(F^{r-1}))
\end{equation}
\end{linenomath}
where $F^{r}_{Seg}$ denotes the features in the $r$ up-sampling layers in the decoder of the segmentation model; $Upsampling$ is the up-sampling operation with scale factor $s=2$. Given the uncertainty map $\mathcal{B}\left(i,j,k\right)$ adopted in Sec.\ref{subsec:RDS}, we can achieve the boundary prior for each learning stage $r$ as $\mathcal{B}^{r}\left(i,j,k\right)\in \mathbb{R}^{W_{r} \times H_{r} \times D_{r}}$; we omit the position $\left(i,j,k\right)$ for brevity, and the boundary prior is then denoted as: $\mathcal{B}^{r}\in \mathbb{R}^{W_{r} \times H_{r} \times D_{r}}$; Likewise,the predicted distribution prior is then denoted as $\mathcal{P}^{r} \in \mathbb{R}^{Nc\times W_{r} \times H_{r} \times D_{r}}$. At first, the feature maps are enhanced by multiplying with the boundary prior, which forces the network to pay more attention to the boundary regions: 
\begin{linenomath}
\begin{equation}
F^{r}_{\mathcal{B}} = F^{r}\otimes \mathcal{B}^{r}
\end{equation}
\end{linenomath}
where $\otimes$ denotes the element-wise multiplication operation. $F^{r}_{\mathcal{B}}$ represents the boundary-enhanced feature maps. Additionally, to fully exploit the predicted region class distribution prior, we first transfer the predicted region distribution by applying a sequence of encoding operations. Upon carrying out those transformations, a weighting matrix that encodes voxel-wise channel importance information is produced. Then we multiply the original feature maps with the weighting matrix, and the region distribution-enhanced feature maps are created. The above process can be illustrated as follows:
\begin{linenomath}
\begin{equation}
F^{r}_{D} = F^{r}\otimes T_{f}(\mathcal{P}^{r})
\end{equation}
\end{linenomath}
where $T_{f}(\cdot)$ denotes the transformation functions which incorporated
sequence of operations, including $3\times3$ convolution, batch normalization and ReLU. $F^{r}_{\mathcal{D}}$ represents the distribution-enhanced feature maps. Finally, we combine the above boundary-enhanced, distribution-enhanced feature maps and the original feature maps as follows:
\begin{linenomath}
\begin{equation}
F^{r}_{e} = F^{r} + F^{r}_{\mathcal{B}} + F^{r}_{D}
\end{equation}
\end{linenomath}

By conducting the explicit attention in the PPM, the priors learned from easier stages are effectively transferred to the hard stages, and different stages in the curriculum learning framework are closely connected.
\subsection{Mixed Loss Functions Effectively Reduce Objective Mismatch}\label{subsec:mlf}
The proposed CLDL is among the first to effectively mitigate the objective mismatch issue in LDL-based segmentation by combining distribution loss and segmentation loss. In fact, one of the key issues of existing LDL-based methods is the objective mismatch problem \cite{wang2021re,wang2021label}. Specifically, the objective mismatch in the LDL-based segmentation task lies in the discrepancies between minimizing the distance of distributions and maximizing the segmentation accuracy. In this work, we first adopt the Kullback-Leibler (KL) divergence loss to supervise the task of estimating region distribution maps for the first three easier tasks ($r\in\{1,2,3\}$), and the total distribution loss for these stages are as follows:
\begin{linenomath}
\begin{equation}
\hat{\mathcal{L}}_{K L}= \sum_{r=1}^{3}\mathcal{L}_{K L}^{r}
\end{equation}
\end{linenomath}
where $\mathcal{L}_{K L}^{r}$ denotes the Kullback-Leibler (KL) divergence loss between predicted and GT region distribution maps at stage $r$. However, for the last curriculum stage with $r=4$, considering that the target region distribution maps for $r=4$ are categorical distributions in all pixels (a.k.a, pixel-wise one-hot encoding), we then utilized the combination of weighted cross-entropy loss ($\mathcal{L}_{wce}$) and the Dice loss \cite{milletari2016v, drozdzal2016importance} ($\mathcal{L}_{dc}$) to supervise the final curriculum learning stage, which are illustrated as follows: 
\begin{linenomath}
\begin{equation}
\mathcal{L}_{wce}=-\frac{1}{M} \sum_{m=1}^{M} \sum_{c=0}^{Nc-1} w^{c} y_{m}^{c} \log \hat{y}_{m}^{c}
\end{equation}
\end{linenomath}
\begin{linenomath}
\begin{equation}
\mathcal{L}_{dc}=1-\frac{2 \sum_{c=0}^{Nc-1} \sum_{m=1}^M y_m^c \hat{y}_m^c}{\sum_{c=0}^{Nc-1} \sum_{m=1}^M y_m^c+\sum_{c=0}^{Nc-1} \sum_{m=1}^M \hat{y}_m^c}
\end{equation}
\end{linenomath}
where $\hat{y}^{c}_{m}$ indicates the probability that voxel $m$ belongs to class $c$; $M$ denotes the total number of voxels. $y^{c}_{m}$ represents ground truth binary indicator of class $c$ of voxel $m$. $w^{c}$ is the weight of class $c$, which is calculated by: $w^{c} = 1-\frac{V^{c}}{\sum_{0}^{Nc-1}V^{c}}$, where $V^{c}$ is the number of voxels for class $c$. Finally, we add up all the loss functions adopted in the proposed framework:
\begin{linenomath}
\begin{equation}
\mathcal{L}_{Total}= \hat{\mathcal{L}}_{K L}+ \alpha\mathcal{L}_{wce} + \beta\mathcal{L}_{dc}
\end{equation}	
\end{linenomath}
where $\alpha$, $\beta$ represent the relative weights to balance the importance of different losses. Specifically, in both brain tumor segmentation and whole heart segmentation tasks, we empirically set $\alpha=\beta=1$ in all of our experiments.

By simultaneously optimizing the model with distribution loss and segmentation loss in different curriculum stages, the proposed framework 
effectively resolve the objective mismatch problem and significantly improves the segmentation performance in LDL-based segmentation tasks.

\section{Experimental Setup}
\subsection{Datasets}
We evaluate the performance of the proposed CLDL on two significant tasks with different anatomy structures and imaging modalities: the Multimodal Brain Tumor Segmentation Challenge 2018 (BraTS2018 \footnote{https://www.med.upenn.edu/sbia/brats2018.html}) and MICCAI 2017 Multi-Modality Whole Heart Segmentation (MM-WHS2017 \footnote{http://www.sdspeople.fudan.edu.cn/zhuangxiahai/0/mmwhs/}).
\subsubsection{BraTS2018}
The BraTS2018 dataset \cite{menze2014multimodal,bakas2017advancing,bakas2018identifying,bakas2017segmentation,bbakas2017segmentation2} evaluates the proposed CLDL on brain lesion structures with multi-modality MR images. It contains 285 cases of annotated training sets and 66 cases of validation sets without annotations. Each case of the patient consists of four MRI sequences: T1-weighted (T1), T2-weighted (T2), post-contrast T1-weighted (T1ce), and Fluid Attenuated Inversion
Recovery (FLAIR). The size of 3D MR volume is 240$\times$240$\times$155. Each of the training data includes four class labels: the background and healthy tissues (label 0), necrotic and non-enhancing tumor (label 1, NCR), peritumoral edema (label 2, ED), and GD-enhancing tumor (label 4, ET). We evaluate the models on the validation dataset, and the evaluation process is carried out on the official online evaluation platform of BraTS2018.
\subsubsection{MM-WHS2017}
The MM-WHS2017 dataset \cite{zhuang2019evaluation} evaluates the proposed CLDL on cardiac structures with CT images. It contains 20 cases of annotated training sets and 40 cases of testing sets. The in-plane resolution of the axial slices is 0.78$\times$0.78 mm, and the average slice thickness is 1.60 mm. Each of the training data has seven class labels which represent different substructures of the heart, including left ventricle (LV), left atrium (LA), right ventricle (RV), right atrium (RA), ascending aorta (AO), myocardium of LV (MYO), and pulmonary artery (PA). We evaluate the models on the testing data by utilizing the encrypted data and evaluation tools provided by the organizer.
\begin{table*}
	\centering	
	\caption{Ablation study of the proposed CLDL on BRATS2018 validation set with Dice coefficient and Hausdorff distance. The definitions of each models are described at Section \ref{subsec:ablation_study}. The best result is in bold text for better illustration.}	
	\label{tab:brats_ablation}
	\setlength{\tabcolsep}{1.5mm} % 此处将表格按照页面宽度调整		
	{\begin{adjustbox}{max width=\linewidth}\begin{tabular}[]{lccccccc}			
			%\toprule
			\hline	
			\multirow{2}{*}{Methods}& \multicolumn{3}{c}{DSC} & \multicolumn{3}{c}{Hausdorff95(mm)} \\
			%\hline
			\cline{2-7}
			& ET& WT & TC &ET  &WT  &TC \\		
			\hline
			Baseline&0.755$\pm$0.276 &0.891$\pm$0.138 & 0.811$\pm$0.225 & 3.696$\pm$6.665 &5.720$\pm$10.985 &7.832$\pm$13.329  \\					
			%			Baseline*&0.712$\pm$0.369 &0.873$\pm$0.247 & 0.785$\pm$0.324 & 5.428$\pm$5.637 &6.514$\pm$9.658 &9.642$\pm$12.426  \\			
			CLDL (w/o R-LDL ) &0.762$\pm$0.264	&0.909$\pm$0.058	&0.826$\pm$0.183	&3.064$\pm$4.225	&4.819$\pm$6.921	&7.537$\pm$13.813 \\
			CLDL (w/o PPM ) &0.779$\pm$0.238	&0.909$\pm$0.055	&0.825$\pm$0.203	&3.779$\pm$6.100	&4.851$\pm$7.922	&7.382$\pm$13.503 \\
			CLDL ($r\in \left\lbrace 4\right\rbrace$)&0.754$\pm$0.176	&0.896$\pm$0.304	&0.822$\pm$0.271	&3.843$\pm$6.458	&4.867$\pm$	5.014	&7.732$\pm$14.453\\
			CLDL ($r\in \left\lbrace 3, 4\right\rbrace$)&0.758$\pm$0.243	&0.899$\pm$0.108	&0.828$\pm$0.181	&3.816$\pm$7.398	&4.763$\pm$	6.510	&7.607$\pm$13.277\\
			CLDL ($r\in \left\lbrace 2,3,4\right\rbrace$)&0.753$\pm$0.282	&0.908$\pm$0.062	&0.834$\pm$0.190	&3.553$\pm$5.751	&4.958$\pm$	7.234	&7.430$\pm$13.225\\
			
			CLDL ($r\in \left\lbrace 0,1,2,3,4\right\rbrace$)&0.764$\pm$0.167	&0.904$\pm$0.051	&0.831$\pm$0.232	&3.213$\pm$4.561	&4.836$\pm$	6.473	&7.521$\pm$12.356\\
			
			CLDL &\textbf{0.808$\pm$0.198}	&\textbf{0.910$\pm$0.057}	&\textbf{0.835$\pm$0.185}	&\textbf{2.991$\pm$3.840}	&\textbf{4.624$\pm$6.586}	&\textbf{7.356$\pm$13.664} \\
			
			%			CLDL (N=4)&-$\pm$-	&-$\pm$0.062	&-$\pm$0.190	&-$\pm$5.751	&-$\pm$	7.234	&-$\pm$13.225\\			
			%\bottomrule	
			\hline		
	\end{tabular}\end{adjustbox}}				
\end{table*}
\subsection{Evaluation Metrics}
We evaluate the segmentation performance of the proposed CLDL in two aspects: for the brain tumor segmentation task, we follow \cite{liu2021canet} and adopt Dice coefficient (DSC) and Hausdorff Distance ($HD$); for the whole heart segmentation task, we follow \cite{wang2021few} and utilize Dice coefficient, Jaccard index, and Hausdorff Distance ($HD$) to show the quantitative superiority of the CLDL. 
\begin{figure}
	\centering
	\includegraphics[height=7.97cm,width=8.8cm]{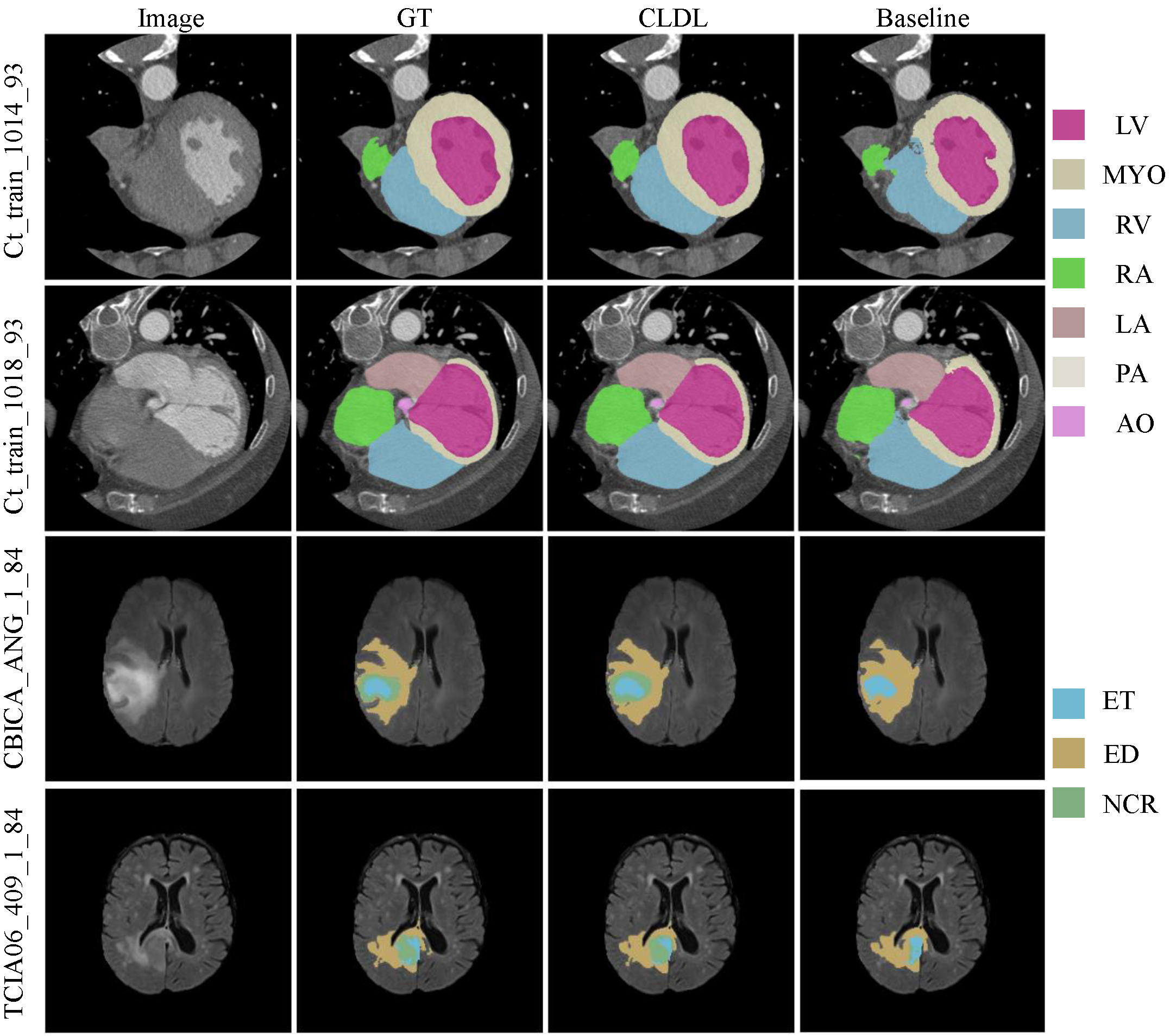}
	% \ColorSquare{0.502,0.682,0.502}
	\caption[]{The qualitative evaluation shows the superior segmentation results of the proposed CLDL compared to the baseline model on BraTS2018 and MM-WHS2017 training set.} 
	\label{fig:ablation_brats}
\end{figure} 
\subsection{Implementation Details}\label{sec:training_details}
In this work, we choose 3D U-Net as the backbone network of the proposed framework. Specifically, in our implementation, we utilize the 3D U-Net variants from \cite{isensee2018no} and \cite{yang2017hybrid} for brain tumor segmentation and whole heart segmentation tasks, respectively. It is worth noting that our proposed method is rather general and can be easily migrated to other encoder-decoder architectures. Our model was trained on the NVIDIA RTX 2080Ti GPU. In total, we trained the model for 50000 and 40000 iterations for brain tumor and whole heart segmentation tasks, respectively. In the training stage, we followed \cite{luo2020hdc,isensee2018no} and randomly cropped 128$\times$128$\times$128 patches on the BraTS2018 dataset. Similarly, we followed the implementations in \cite{ye2019multi,yang2017hybrid} and first resized the CT Volume and its label with a resizing ratio of 0.6 and then randomly cropped 96$\times$96$\times$96 patches. For data pre-processing, we normalized the data by subtracting the mean and dividing by the standard deviation.
To address the potential over-fitting issue, we adopted data augmentation techniques, including random rotation, mirror operation, etc. Besides, we utilized the Adam optimizer for both tasks and empirically set the initial learning rate to 1e-4 and 1e-3 for brain tumor segmentation and whole heart segmentation tasks, respectively. More importantly, the learning rate decayed by multiplying 0.2 every 25000 epochs for both tasks. We set the batch size to 2 and 1 for brain tumor and whole heart segmentation tasks, respectively.
In the testing stage, we cropped the same size of patches as in the training stage for both tasks. Furthermore, we follow \cite{yang2017hybrid}, then adopted the sliding window and overlap-tiling strategies to recover predictions of the whole volume and removed tiny isolated connected components in predictions in both tasks. 
\begin{table*}
	\centering	
	\caption{Ablation study of the proposed CLDL on MM-WHS2017 testing set. The definitions of each models are described at Section \ref{subsec:ablation_study}.	
		The evaluation metrics contains Dice coefficient, Jaccard and Hausdorff distance for sub-structures, and Average$\pm$STD for the whole heart segmentation. The bold text represents the best result in that column.}
	\label{tab:mmwhs_ablation}
	\setlength{\tabcolsep}{1.5mm} % 此处将表格按照页面宽度调整		
	{\begin{adjustbox}{max width=\linewidth}\begin{tabular}[]{llccccccccc}			
			\toprule	
			%dd &\multicolumn{5}{c}{Evaluation Metrics}
			%\midrule
			%\hline	
			& \multirow{2}{*}{Methods} & \multicolumn{8}{c}{Substructures} & \multirow{2}{*}{WHS} \\
			\cline{3-10}
			& &LV &MYO &RV &LA  & RA &AO  &PA  &MEAN &\\					
			\hline
			\multirow{6}{*}{DSC}
			
			& Baseline &0.908	&0.840	&0.886	&0.922	&0.842	&0.908	&0.751	&0.865	&0.881	$\pm$0.090
			\\
			%			& Baseline* &0.868	&0.822	&0.857	&0.892	&0.832	&0.885	&0.731	&0.841	&0.852	$\pm$0.103
			& CLDL (w/o PPM) &0.919	&0.868	&0.894	&0.927	&0.846	&0.927	&0.820	&0.886	&0.896	$\pm$0.107
			\\
			& CLDL (w/o R-LDL) &0.916	&0.869	&0.895	&0.922	&0.840	&0.931	&0.804	&0.882	&0.893	$\pm$0.106
			\\
			& CLDL ($r\in \left\lbrace 4\right\rbrace$) &0.912	&0.854	&0.889	&0.924	&0.838	&0.918	&0.812	&0.878	&0.887	$\pm$0.064
			\\
			& CLDL ($r\in \left\lbrace 3,4\right\rbrace$) &0.921	&0.869	&0.893	&0.928	&0.840	&0.926	&0.828	&0.887	&0.895	$\pm$0.082
			\\
			& CLDL ($r\in \left\lbrace 2,3,4\right\rbrace$) &0.914	&0.871	&0.894	&0.925	&0.842	&0.927	&0.826	&0.886	&0.895	$\pm$0.084 \\
			
			& CLDL ($r\in \left\lbrace 0,1,2,3,4\right\rbrace$) &0.916	&0.881	&0.904	&0.928	&0.852	&0.917	&0.831	&0.888	&0.901	$\pm$0.084\\
			
			& CLDL &\textbf{0.932}	&\textbf{0.892}	&\textbf{0.895}	&\textbf{0.929}	&\textbf{0.848}	&\textbf{0.933}	&\textbf{0.830}	&\textbf{0.894}	&\textbf{0.905}	$\pm$\textbf{0.086}
			\\
			%\cline{2-9}		
			\hline
			\multirow{6}{*}{Jaccard}	
			& Baseline &0.845	&0.746	&0.802	&0.859	&0.760	&0.843	&0.647	&0.786	&0.797	$\pm$0.115
			\\
			%			& Baseline* &0.804	&0.725	&0.774	&0.825	&0.748	&0.824	&0.626	&0.761	&0.772	$\pm$0.232
			%			\\
			& CLDL w/o PPM &0.860	&0.781	&0.814	&0.869	&0.765	&0.874	&0.714	&0.811	&0.819	$\pm$0.131
			\\
			& CLDL w/o R-LDL &0.854	&0.781	&0.813	&0.859	&0.757	&0.878	&0.696	&0.805	&0.814	$\pm$0.127
			\\
			& CLDL ($r\in \left\lbrace 4\right\rbrace$) &0.851	&0.763	&0.808	&0.861	&0.752	&0.857	&0.692	&0.798	&0.806	$\pm$0.134
			\\
			& CLDL ($r\in \left\lbrace 3,4\right\rbrace$) &0.860	&0.782	&0.812	&0.869	&0.756	&0.873	&0.722	&0.811	&0.817	$\pm$0.107
			\\
			& CLDL ($r\in \left\lbrace 2,3,4\right\rbrace$) &0.853	&0.788	&0.815	&0.863	&0.759	&0.872	&0.717	&0.810	&0.818	$\pm$0.109
			\\
			& CLDL ($r\in \left\lbrace 0,1,2,3,4\right\rbrace$) &0.856	&0.792	&0.825	&0.858	&0.763	&0.881	&0.709	&0.815	&0.822	$\pm$0.215\\
			& CLDL  &\textbf{0.877}	&\textbf{0.809}	&\textbf{0.816}	&\textbf{0.871}	&\textbf{0.768}	&\textbf{0.881}	&\textbf{0.723}	&\textbf{0.821}	&\textbf{0.830}	$\pm$\textbf{0.110}
			\\
			%\cline{2-9}		
			\hline		
			\multirow{6}{*}{HD (mm)}	
			& Baseline &6.922	&11.883	&11.455	&9.332	&14.812	&7.771	&11.412	&10.512	&20.014	$\pm$15.051
			\\
			%			& Baseline* &7.325	&12.753	&11.924	&10.783	&15.982	&9.843	&12.563	&11.596	&24.632	$\pm$18.752
			%			\\
			& CLDL w/o PPM &6.152	&10.667	&10.971	&8.437	&14.279	&6.491	&7.897	&9.171	&17.452	$\pm$6.988
			\\
			& CLDL w/o R-LDL &7.156	&10.696	&12.239	&9.145	&14.632	&6.965	&8.869	&9.957	&19.190	$\pm$7.228
			\\
			& CLDL ($r\in \left\lbrace 4\right\rbrace$) &6.890	&11.654	&10.834	&9.031	&14.576	&6.972	&8.716	&9.810	&17.324	$\pm$11.615
			\\
			& CLDL ($r\in \left\lbrace 3,4\right\rbrace$) &6.740	&11.247	&10.549	&8.787	&14.402	&6.782	&8.411	&9.417	&16.903	$\pm$10.731
			\\
			& CLDL ($r\in \left\lbrace 2,3,4\right\rbrace$) &6.636	&11.12	&10.961	&8.611	&14.049	&6.608	&7.863	&9.407	&17.043	$\pm$10.733
			\\
			& CLDL ($r\in \left\lbrace 0,1,2,3,4\right\rbrace$)&6.476	&11.012	&10.585	&8.567	&14.104	&6.545	&7.652	&9.151	&16.843	$\pm$10.435\\
			& CLDL  &\textbf{5.903}	&\textbf{8.966}	&\textbf{10.801}	&\textbf{8.115}	&\textbf{13.533}	&\textbf{6.327}	&\textbf{7.513}	&\textbf{8.737}	&\textbf{16.255}	$\pm$\textbf{5.589}
			\\
			%\cline{2-9}		
			%\hline				
			\bottomrule			
	\end{tabular}\end{adjustbox}}			
\end{table*}
%\begin{figure}
%	\centering
%	\includegraphics[height=4.088cm,width=8.8cm]{images/ablation_mmwhs_small.png}
%	\caption[]{The qualitative evaluation shows the superior segmentation results of the proposed CLDL compared to the baseline model on MM-WHS2017 training set. From left to right, the column denotes the input image , groundtruth, segmentation results of the CLDL and the baseline.} 
%	\label{fig:ablation_mmwhs}
%\end{figure} 
\begin{table}
	\centering	
	\caption{Quantitative results on the state-of-the-art methods by cross-validation on BraTS2018 training set with Dice coefficient and HD metrics for all the sub-structures. Bold text denotes the best result for that column.}
	\label{tab:BRATS_training}
	\setlength{\tabcolsep}{1.1mm} % 此处将表格按照页面宽度调整		
	{\begin{adjustbox}{max width=\linewidth}\begin{tabular}[]{lccccccc}			
			%\toprule
			\hline	
			\multirow{2}{*}{Methods}& \multicolumn{3}{c}{DSC} & \multicolumn{3}{c}{Hausdorff95(mm)} \\
			\cline{2-7}
			& ET& WT & TC &ET  &WT  &TC  \\		
			\hline		
			3D UNet &0.748	&0.899	&0.848	&3.847	&5.478	&7.169\\
			V-Net &0.751 &0.903 &0.852 & 7.412&6.313 &7.145\\			
			\cite{li2019multi} &0.769 &0.909 &0.864 & 4.231 &4.898 &6.623 \\
			\cite{hua2018multimodal}  &0.758	&0.912 &0.854	&3.876	&4.892	&6.547\\
			\cite{chandra2018context} &0.751	&0.909	&0.865	&7.631	&6.162	&6.743\\	
			\hline
			%CLDL &0.808	&0.910	&0.835	&2.991	&4.624	&7.356\\	
			CLDL &\textbf{0.789}	&\textbf{0.920}	&\textbf{0.891}	&\textbf{3.474}	&\textbf{4.217}	&\textbf{6.432} \\		
			%\bottomrule	
			\hline		
	\end{tabular}\end{adjustbox}}			
\end{table}
\section {Results and Discussions}\label{sec:experiment}
In this section, we conduct both quantitative and qualitative evaluations with different configurations to show the superiority of the proposed method. At first, we perform several ablation studies to demonstrate the effectiveness of the proposed module: R-LDL, TCL, and the PPM. Then we compare the proposed approach with state-of-the-art methods on both BraTS2018 and MM-WHS2017 datasets. In addition, we also compared four LDL-based segmentation methods to further illustrate the advantages of the proposed CLDL. We finally discuss the effect of the choices of different loss functions on the segmentation performance in our framework.
\subsection{Ablation Studies Shows the Improvements of Innovations }\label{subsec:ablation_study}
The ablation studies on both brain tumor segmentation and whole heart segmentation tasks demonstrate significant improvements of our innovations (Table. \ref{tab:brats_ablation}, \ref{tab:mmwhs_ablation}). 
The detailed descriptions of different ablation experiments are as follows:
\begin{itemize}
	\item \textbf{Baseline}: The CLDL without TCL, PPM and R-LDL, a.k.a., the 3D U-Net network.
%	\item \textbf{Baseline*}: Variant of the baseline, which follows \cite{gao2017deep} and performs LDL-based segmentation by optimizing the model with pixel-wise KL-divergence loss.
	\item \textbf{CLDL (w/o R-LDL)}: The CLDL variant without R-LDL but with PPM and TCL in all stages.
	\item \textbf{CLDL (r)}: The CLDL variant without different stages in the TCL.$r\in \left\lbrace 2,3,4\right\rbrace$, $r\in \left\lbrace 3,4\right\rbrace$ and $r\in \left\lbrace 4\right\rbrace$ denote we only kept the R-LDL and PPM pairs in stages $\{2,3,4\}$, $\{3,4\}$ and $\{4\}$ in the TCL, respectively. $r\in \left\lbrace 0,1,2,3,4\right\rbrace$ denotes the variant using extra stage with block size $m=16$ based on the CLDL.   
	\item \textbf{CLDL (w/o PPM)}: The CLDL variant without PPM but with R-LDL and TCL.
	\item \textbf{CLDL}: The ordinary CLDL with both R-LDL, TCL and PPM.
\end{itemize}

%\begin{table}
%	\centering	
%	\caption{Quantitative results of several state-of-the-art methods on BraTS2018 validation set with Dice coefficient and HD metrics for all the sub-structures. Bold text denotes the best result for that column.}	
%	\label{tab:SOTA_BRATS}
%	\setlength{\tabcolsep}{1.1mm} % 此处将表格按照页面宽度调整		
%	{\begin{adjustbox}{max width=\linewidth}\begin{tabular}[]{lccccccc}			
%			%\toprule
%			\hline	
%			\multirow{2}{*}{Methods}& \multicolumn{3}{c}{DSC} & \multicolumn{3}{c}{Hausdorff95(mm)} \\
%			\cline{2-7}
%			& ET& WT & TC &ET  &WT  &TC  \\		
%			\hline		
%			3D UNet &0.755	&0.891	&0.811	&3.696	&5.719	&7.832\\
%			V-Net &0.766 &0.896 &0.810 & 7.210&6.540 &7.820\\			
%			\cite{li2019multi} &0.784 &0.902 &0.828 & 4.124&5.023 &7.128 \\
%			\cite{hua2018multimodal}  &0.777	&0.905 &0.836	&3.510	&5.180	&\textbf{6.280}\\
%			\cite{chandra2018context} &0.767	&0.901	&0.813	&7.570	&6.680	&7.630\\	
%			\hline
%			%CLDL &0.808	&0.910	&0.835	&2.991	&4.624	&7.356\\	
%			CLDL &\textbf{0.810}	&\textbf{0.913}	&\textbf{0.843}	&\textbf{2.568}	&\textbf{4.153}	&6.754\\		
%			%\bottomrule	
%			\hline		
%	\end{tabular}\end{adjustbox}}			
%\end{table}
\begin{figure}
	\centering
	\includegraphics[height=4.143cm,width=8.33cm]{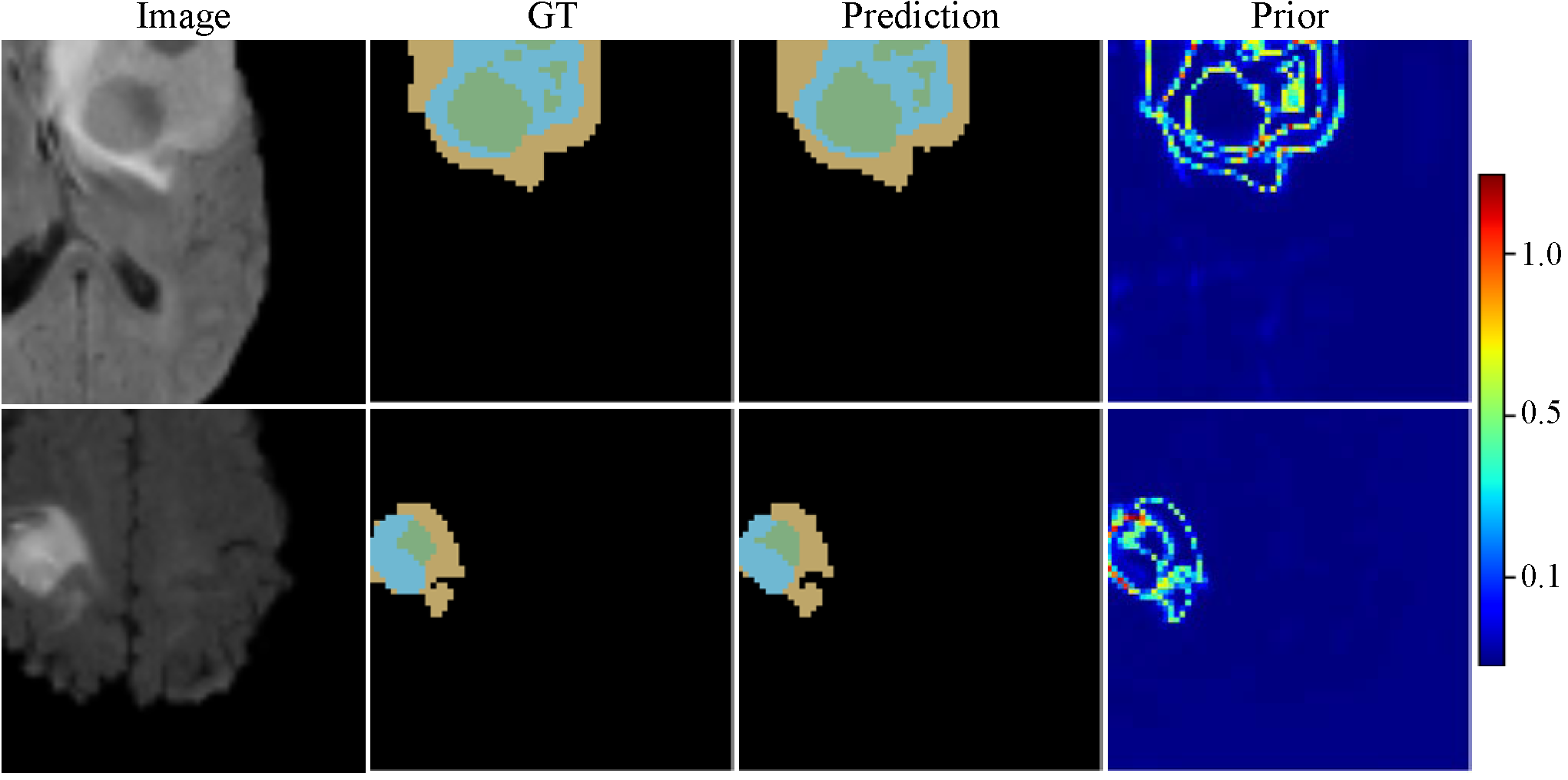}
	\caption[]{The proposed CLDL effectively extracts the boundary priors. Columns from left to right indicates image patch, groundtruth, prediction and boundary prior, respectively. The extracted boundary priors are quite consistent with the actual boundaries, which significantly improve the segmentation of ambiguous regions. (Display color of different classes are defined as: \ColorSquare{necrosis} necrosis,  \ColorSquare{edema} edema, \ColorSquare{enhancing tumor} enhancing tumor)} 
	\label{fig:boundary}
\end{figure} 
\begin{table}
	\centering	
	\caption{Quantitative results of several state-of-the-art methods on BraTS2018 validation set with Dice coefficient and HD metrics for all the sub-structures. Bold text denotes the best result for that column.}	
	\label{tab:SOTA_BRATS}
	\setlength{\tabcolsep}{1.1mm} % 此处将表格按照页面宽度调整		
	{\begin{adjustbox}{max width=\linewidth}\begin{tabular}[]{lccccccc}			
			%\toprule
			\hline	
			\multirow{2}{*}{Methods}& \multicolumn{3}{c}{DSC} & \multicolumn{3}{c}{Hausdorff95(mm)} \\
			\cline{2-7}
			& ET& WT & TC &ET  &WT  &TC  \\		
			\hline		
			3D UNet &0.755	&0.891	&0.811	&3.696	&5.719	&7.832\\
			V-Net &0.766 &0.896 &0.810 & 7.210&6.540 &7.820\\			
			\cite{li2019multi} &0.784 &0.902 &0.828 & 4.124&5.023 &7.128 \\
			\cite{hua2018multimodal}  &0.777	&0.905 &\textbf{0.836}	&3.510	&5.180	&\textbf{6.280}\\
			\cite{chandra2018context} &0.767	&0.901	&0.813	&7.570	&6.680	&7.630\\	
			Ours (CLDL) &\textbf{0.808}	&\textbf{0.910}	&0.835	&\textbf{2.991}	&\textbf{4.624}	&7.356\\			
			%\bottomrule	
			\hline		
	\end{tabular}\end{adjustbox}}			
\end{table}
\begin{figure*}
	\centering
	\includegraphics[height=6.02cm,width=16cm]{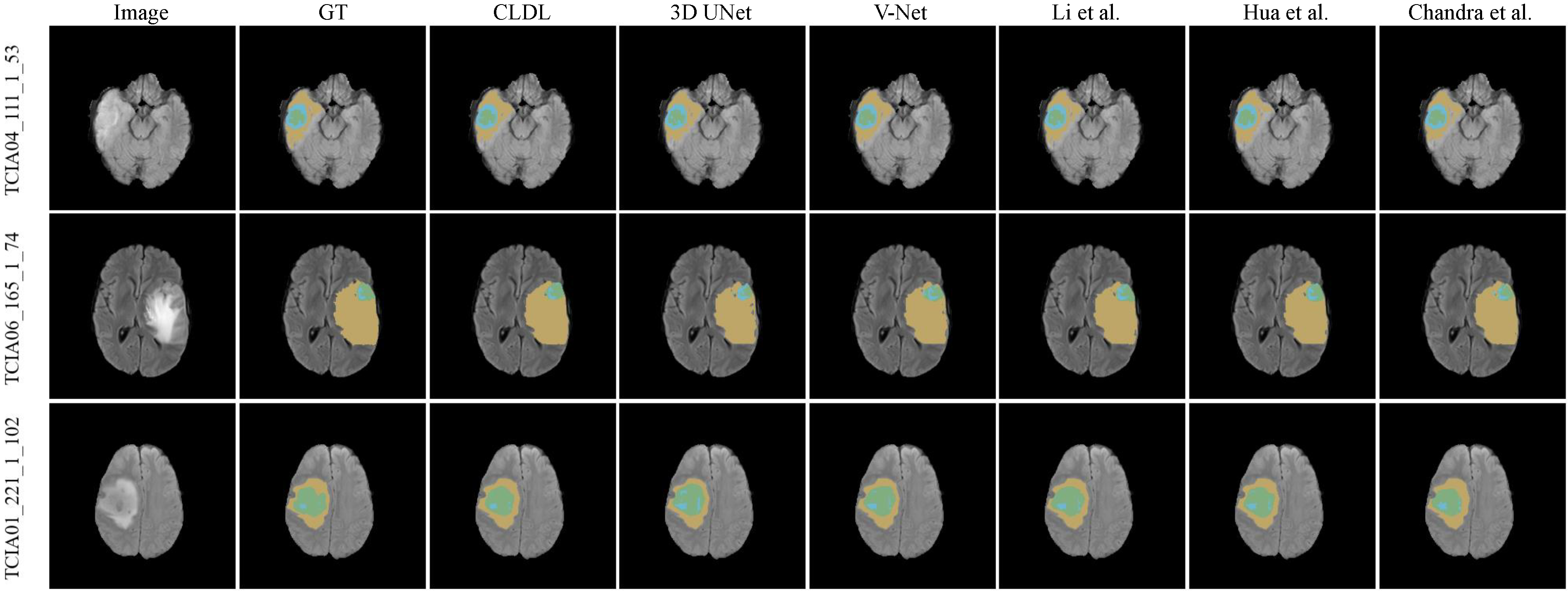}
	\caption[]{The qualitative evaluation demonstrates the visual superiority of the proposed CLDL on BraTS2018 training set compared to five state-of-the-art brain tumor segmentation methods.  (The display color of different classes are defined as: \ColorSquare{necrosis} necrosis,  \ColorSquare{edema} edema, \ColorSquare{enhancing tumor} enhancing tumor)} 
	\label{fig:other_methods_brats}
\end{figure*}
\begin{table*}
	\centering	
	\caption{Quantitative results of more state-of-the-art techniques on BraTS2018 Challenge and recent published papers tested on BRATS2018 benchmark with Dice coefficient and Hausdorff distance. '-' denotes that the results are not reported in their publications. The best results of different sub-structures are denoted as bold in each column. $\dagger$ and $\ddagger$ represents the winner and runner up solutions in BraTS2018 challenge, respectively.}	
	\label{tab:MORE_BRATS_CHELLEGE}
	\setlength{\tabcolsep}{2mm} % 此处将表格按照页面宽度调整		
	{\begin{adjustbox}{max width=\linewidth}\begin{tabular}[]{llccccccc}			
			%\toprule	
			%dd &\multicolumn{5}{c}{Evaluation Metrics}
			%\midrule
			\hline	
			& & & \multicolumn{3}{c}{DSC} & \multicolumn{3}{c}{Hausdorff95(mm)} \\
			\hline
			& Methods & & ET& WT & TC &ET  &WT  &TC \\					
			\hline	
			\multirow{6}{*}{Ensemble}	
			&\multirow{2}*{\cite{isensee2018no}$\ddagger$} &Mean: &0.806 & 0.909 &\textbf{0.852}&2.740 & 5.83& 7.200 \\
			& &StdDev: &- &- & -&- &-& - \\
			\cline{2-9}		
			&\multirow{2}*{\cite{sun2018tumor}} &Mean: &0.805 & 0.904 & 0.849&2.777 & 6.327& 6.373 \\
			& &StdDev: &- &- & -&- &-& - \\
			\cline{2-9}
			&\multirow{2}*{ \cite{mckinley2018ensembles}} &Mean: &0.796 & 0.903 & 0.847&3.550 & 4.170& \textbf{4.930} \\
			& &StdDev: &0.227 &0.060 & 0.178&3.352 &9.744& 13.698 \\
			%\cline{2-9}
			\hline
			\multirow{10}{*}{Single Prediction}
			&\multirow{2}*{\cite{myronenko20183d}$\dagger$} &Mean: &\textbf{0.816} & 0.904 & \textbf{0.860}&3.805 &\textbf{4.483}& 8.278 \\
			& &StdDev: &- &- & -&- &-& - \\
			\cline{2-9}
			&\multirow{2}*{\cite{liu2021canet}} &Mean: &0.767 & 0.898 & 0.834&3.859 & 6.685& 7.674 \\
			& &StdDev: &0.247 &0.082 & 0.167&11.690 &10.135& 14.981 \\
			\cline{2-9}
			
			&\multirow{2}*{\cite{zhang2021cross}} &Mean: &0.791 & 0.903 & 0.836&3.992 & 4.998& \textbf{6.369} \\
			& &StdDev: &- &- & -&- &-& - \\
			\cline{2-9}
			
			&\multirow{2}*{\cite{zhang2020exploring}} &Mean: &0.782 & 0.896 & 0.824&3.567 & 5.733& 9.270 \\
			& &StdDev: &0.232 &0.062 & 0.173&4.286 &7.665& 13.238 \\
			\cline{2-9}
			
%			&\multirow{2}*{Ours (CLDL)} &Mean: &0.809 & \textbf{0.912} & 0.836&\textbf{2.977} & 4.616& 7.345 \\
%			& &StdDev: &0.234 &0.064 & 0.197 &3.964 &6.574& 13.742 \\
			&\multirow{2}*{Ours (CLDL)} &Mean: &0.808 & \textbf{0.910} & 0.835&\textbf{2.991} & 4.624& 7.356 \\
		& &StdDev: &0.198 &0.057 & 0.185 &3.384 &6.586& 13.664 \\		
			\hline			
			%\bottomrule			
	\end{tabular}\end{adjustbox}}			
\end{table*}
\begin{table*}
	\centering	
	\caption{Quantitative results on the state-of-the-art methods by cross-validation on MM-WHS2017 training set with Dice coefficient, jaccard and HD metrics for all the sub-structures. 'WHS' denotes the metric for whole heart segmentation, which is evaluated with Average$\pm$STD. Bold text denotes the best result for that column.}
	\label{tab:cross_valiation_MMWHS}
	\setlength{\tabcolsep}{1.5mm} % 此处将表格按照页面宽度调整		
	{\begin{adjustbox}{max width=\linewidth}\begin{tabular}[]{llccccccccc}			
			\toprule	
			%dd &\multicolumn{5}{c}{Evaluation Metrics}
			%\midrule
			%\hline	
			& \multirow{2}{*}{Methods} & \multicolumn{8}{c}{Substructures} & \multirow{2}{*}{WHS} \\
			\cline{3-10}
			& &LV &MYO &RV &LA  & RA &AO  &PA  &MEAN &\\					
			\hline
			\multirow{5}{*}{DSC}
			& 3D UNet &0.915	&0.856	&0.883	&0.914	&0.826	&0.923	&0.794	&0.873	&0.884	$\pm$0.286
			\\
			& V-Net &0.922	&0.846	&0.878	&0.916	&0.829	&0.921	&0.792	&0.872	&0.884	$\pm$0.147
			\\
			& \cite{yang2017hybrid} &0.908 &0.840 	&0.886 	&0.922 	&0.842 	&0.908 	&0.700 	&0.858 	&0.876$\pm$0.125  \\
			& \cite{ye2019multi} &0.920 &0.865 	&0.878 	&0.922 	&0.840 	&0.919 	&0.788 	&0.876 	&0.887$\pm$0.217  \\
			%			& Ours (CLDL) &0.932	&0.892	&0.895	&0.929	&0.848	&0.933	&0.83	&0.894	&0.905	$\pm$0.086\\
			& Ours (CLDL) &\textbf{0.926}	&\textbf{0.878}	&\textbf{0.886}	&\textbf{0.925}	&\textbf{0.854}	&\textbf{0.925}	&\textbf{0.830}	&\textbf{0.889}	&\textbf{0.901}	$\pm$\textbf{0.356}
			\\
			%\cline{2-9}		
			\hline
			\multirow{5}{*}{Jaccard}	
			
			& 3D UNet &0.852	&0.768	&0.802	&0.848	&0.747	&0.872	&0.676	&0.795	&0.807	$\pm$0.132
			\\
			& V-Net &0.849	&0.755	&0.798	&0.846	&0.744	&0.854	&0.677	&0.789	&0.801	$\pm$0.235
			\\
			& \cite{yang2017hybrid} &0.839 	&0.734 	&0.798 	&0.846 	&0.752 	&0.833 	&0.665 	&0.781 	&0.792$\pm$0.236  \\
			& \cite{ye2019multi} &0.852 	&0.778 	&0.782 	&0.858 	&0.744 	&0.859 	&0.692 	&0.795 	&0.812$\pm$0.254  \\
			%			& Ours (CLDL) &0.877	&0.809	&0.816	&0.871	&0.768	&0.881	&0.723	&0.821	&0.830	$\pm$0.110\\
			& Ours (CLDL) &\textbf{0.864}	&\textbf{0.802}	&\textbf{0.813}	&\textbf{0.862}	&\textbf{0.761}	&\textbf{0.867}	&\textbf{0.722}	&\textbf{0.813}	&\textbf{0.824}	$\pm$\textbf{0.181}
			\\
			%\cline{2-9}		
			\hline		
			\multirow{5}{*}{HD (mm)}	
			
			& 3D UNet &8.369	&11.465	&13.531	&10.752	&16.412	&8.061	&8.772	&11.052	&18.656	$\pm$12.451
			\\
			& V-Net &7.467	&11.358	&11.012	&9.294	&15.115	&8.032	&8.947	&10.175	&18.216	$\pm$9.473
			\\
			& \cite{yang2017hybrid} &8.342 	&13.187 &11.958 &10.635 	&15.867 &8.873 	&12.947 &11.687 &21.342$\pm$14.146 \\
			& \cite{ye2019multi} &6.982 	&9.845 	&11.742 	&10.125 	&14.674 	&6.953 	&10.533 	&10.122 	&17.632$\pm$ 6.364  \\
			%			& Ours (CLDL) &5.903	&8.966	&10.801	&8.115	&13.533	&6.327	&7.513	&8.737	&16.255	$\pm$5.589
			%			\\
			& Ours (CLDL) &\textbf{6.215}	&\textbf{9.148}	&\textbf{10.829}	&\textbf{8.431}	&\textbf{14.024}	&\textbf{6.778}	&\textbf{8.512}	&\textbf{9.134}	&\textbf{16.784}	$\pm$\textbf{6.538}
			\\
			%\cline{2-9}		
			%\hline				
			\bottomrule			
	\end{tabular}\end{adjustbox}}			
\end{table*}

Table \ref{tab:brats_ablation}, \ref{tab:mmwhs_ablation} demonstrates that the proposed CLDL outperforms the 3D U-Net baseline by a large margin in all metrics for both datasets. Our CLDL significantly improves the mean Dice by 3.89$\%$ and decreases the mean Hausdorff distance (HD) by 13.21$\%$ for the brain tumor segmentation task compared to the baseline network. It also increases the mean Dice and the mean Jaccard by 3.34$\%$ and 4.40$\%$ and decreases the mean HD by 16.07$\%$ for the whole heart segmentation task. However, the performances are significantly decreased if the R-LDL is removed, especially for the enhancing tumor (ET) structure in brain tumor segmentation tasks, which declines from 0.808 to 0.762. Likewise, a performance decline from 0.892 to 0.869 on mean Dice for the MYO is experienced in the whole heart segmentation task. The performance degradation demonstrates that the more balanced label distributions and region-wise distribution supervision in R-LDL significantly improve the imbalanced model learning.
\begin{figure*}
	\centering
	\includegraphics[height=6.658cm,width=16.2cm]{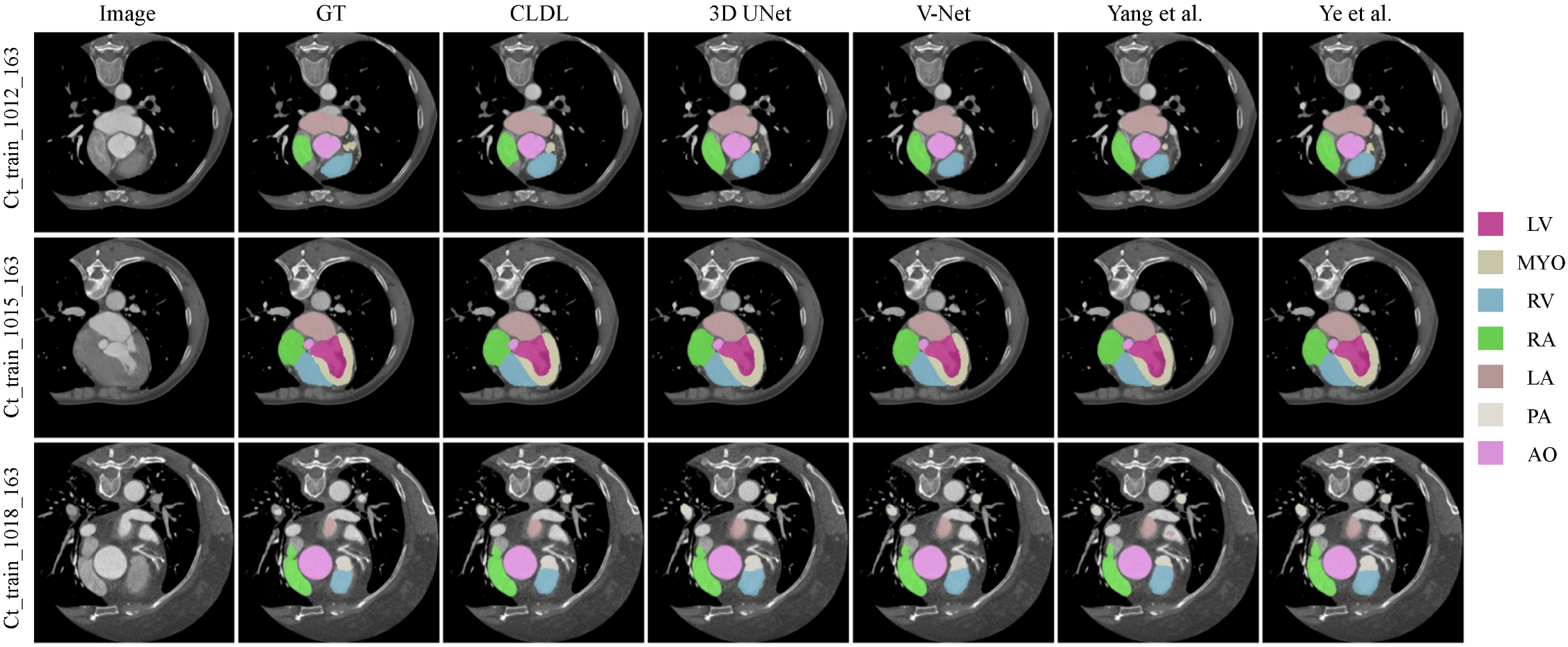}
	\caption[]{The qualitative evaluation demonstrates the visual superiority of the proposed CLDL on MM-WHS2017 training set compared to four state-of-the-art whole heart segmentation methods.}
	\label{fig:other_methods_mmwhs}
\end{figure*} 
Furthermore, the performance deteriorates significantly in both datasets for the CLDL variant without PPM, especially for the HD metric. Specifically, the HD of enhancing tumor (ET) dramatically declines 26.33$\%$, and deceases 3.8$\%$ on the whole heart segmentation task for CLDL compared to the variant without PPM. This proves the significance of PPM for connecting easy and hard learning stages in curriculum learning by effectively exploiting priors in the network. Moreover, we performs several experiments to demonstrate the effectiveness of the proposed TCL. CLDL ($r\in \left\lbrace 3,4\right\rbrace$) and CLDL ($r\in \left\lbrace 2,3,4\right\rbrace$) are two variants which skip some stages in the framework. Results in Table \ref{tab:brats_ablation}, \ref{tab:mmwhs_ablation} indicate that the CLDL achieved better performance than both variants in most of the metrics. For brain tumor segmentation, the CLDL increases the mean Dice by 2.35$\%$, 1.56$\%$ and decreases the mean HD by 6.48$\%$, 4.11$\%$ compared to CLDL ($r\in \left\lbrace 3,4\right\rbrace$) and  CLDL ($r\in \left\lbrace 2,3,4\right\rbrace$), respectively. For whole heart segmentation, the CLDL improves the mean Dice by 1.14$\%$, 0.98$\%$ and reduces the mean HD by 6.31$\%$, 6.21$\%$, respectively. The performance improvements further prove that the proposed easy-to-hard learning curriculum effectively enhances the learning process in LDL-based segmentation tasks. Moreover, we also tested the proposed CLDL with greater block size. We chose block size  $m=16$ because it is the largest block size allowed in our framework, which is restricted by feature dimensions in the segmentation model.  It turns out that the performance of CLDL ($r\in \left\lbrace 0,1,2,3,4\right\rbrace$) deceased in both datasets compared to the CLDL. Hence, the proposed configuration is the best choice in the framework. The deterioration is caused by the coarse details provided in stages with too large block sizes, they cannot provide enough guidance in the initial stage, thus misleading the feature learning in the latter stages.

%Moreover, we also compare our method with existing LDL-based segmentation method proposed by \cite{gao2017deep}, we name it 'baseline*'. Table \ref{tab:brats_ablation}, \ref{tab:mmwhs_ablation} shows that the proposed CLDL significantly improves the segmentation performance in all metrics for both datasets compared to the LDL-based segmentation in \cite{gao2017deep}. More importantly, the 'baseline*' achieves worse results than the normal 'baseline' model due to the imbalanced distribution learning and the objective mismatch in exiting LDL-based segmentation models. Our proposed CLDL effectively addresses the above problems and dramatically improves the segmentation performance.
\begin{table*}
	\centering	
	\caption{Quantitative results of several state-of-the-art methods on MM-WHS2017 testing set with Dice coefficient, jaccard and HD metrics for all the sub-structures. 'WHS' denotes the metric for whole heart segmentation, which is evaluated with Average$\pm$STD. Bold text denotes the best result for that column.}	
	\label{tab:SOTA_MMWHS}
	\setlength{\tabcolsep}{1.5mm} % 此处将表格按照页面宽度调整		
	{\begin{adjustbox}{max width=\linewidth}\begin{tabular}[]{llccccccccc}			
			\toprule	
			%dd &\multicolumn{5}{c}{Evaluation Metrics}
			%\midrule
			%\hline	
			& \multirow{2}{*}{Methods} & \multicolumn{8}{c}{Substructures} & \multirow{2}{*}{WHS} \\
			\cline{3-10}
			& &LV &MYO &RV &LA  & RA &AO  &PA  &MEAN &\\					
			\hline
			\multirow{5}{*}{DSC}
			& 3D UNet &0.920	&0.868	&0.891	&0.921	&0.838	&0.932	&0.820	&0.885	&0.894	$\pm$0.067
			\\
			& V-Net &0.927	&0.853	&0.884	&0.922	&0.833	&0.930	&0.812	&0.880	&0.890	$\pm$0.057
			\\
			& \cite{yang2017hybrid} &0.908 &0.840 	&0.886 	&0.922 	&0.842 	&0.908 	&0.751 	&0.865 	&0.881$\pm$0.090  \\
			& \cite{ye2019multi} &0.923 	&0.879 	&0.881 	&0.925 	&0.845 	&0.923 	&0.789 	&0.881 	&0.894$\pm$0.109  \\
			& Ours (CLDL) &\textbf{0.932}	&\textbf{0.892}	&\textbf{0.895}	&\textbf{0.929}	&\textbf{0.848}	&\textbf{0.933}	&\textbf{0.83}	&\textbf{0.894}	&\textbf{0.905}	$\pm$\textbf{0.086}
			\\
			%\cline{2-9}		
			\hline
			\multirow{5}{*}{Jaccard}	
			
			& 3D UNet &0.859	&0.777	&0.808	&0.857	&0.752	&0.880	&0.709	&0.806	&0.814	$\pm$0.091
			\\
			& V-Net &0.869	&0.755	&0.798	&0.858	&0.744	&0.876	&0.694	&0.799	&0.807	$\pm$0.092
			\\
			& \cite{yang2017hybrid} &0.845 	&0.746 	&0.802 	&0.859 	&0.760 	&0.843 	&0.647 	&0.786 	&0.797$\pm$0.115  \\
			& \cite{ye2019multi} &0.865 	&0.794 	&0.798 	&0.863 	&0.766 	&0.868 	&0.675 	&0.804 	&0.815$\pm$0.132  \\
			& Ours (CLDL) &\textbf{0.877}	&\textbf{0.809}	&\textbf{0.816}	&\textbf{0.871}	&\textbf{0.768}	&\textbf{0.881}	&\textbf{0.723}	&\textbf{0.821}	&\textbf{0.830}	$\pm$\textbf{0.110}
			\\
			%\cline{2-9}		
			\hline		
			\multirow{5}{*}{HD (mm)}	
			
			& 3D UNet &7.438	&10.63	&12.261	&9.685	&15.029	&6.366	&8.305	&9.873	&17.798	$\pm$10.861
			\\
			& V-Net &6.546	&10.965	&10.184	&8.383	&13.717	&7.092	&8.281	&9.281	&17.135	$\pm$8.917
			\\
			& \cite{yang2017hybrid} &6.922 	&11.883 &11.455 &9.332 	&14.812 &7.771 	&11.412 &10.512 &20.014$\pm$15.051 \\
			& \cite{ye2019multi} &6.587 	&9.635 	&11.160 	&9.631 	&14.276 	&6.123 	&9.291 	&9.529 	&17.748$\pm$ 6.789  \\
			& Ours (CLDL) &\textbf{5.903}	&\textbf{8.966}	&\textbf{10.801}	&\textbf{8.115}	&\textbf{13.533}	&\textbf{6.327}	&\textbf{7.513}	&\textbf{8.737}	&\textbf{16.255}	$\pm$\textbf{5.589}
			\\
			%\cline{2-9}		
			%\hline				
			\bottomrule			
	\end{tabular}\end{adjustbox}}			
\end{table*}
Additionally, we also show several qualitative evaluations for the visual superiority of our proposed CLDL. Fig. \ref{fig:ablation_brats} shows that the proposed CLDL obtained superior segmentation details than the baseline model, especially for the boundary regions. This further proves the advantages of the proposed CLDL method. Fig. \ref{fig:boundary} demonstrates that the proposed CLDL effectively extracts the boundary priors, which are consistent with the actual boundaries. The accurate boundary priors further improve the segmentation of ambiguous regions.
\begin{table}
	\centering	
	\caption{Quantitative results of more state-of-the-art techniques on MM-WHS2017 Challenge and recent published papers tested on MM-WHS2017 benchmark with Dice coefficient, Jaccard and Hausdorff distance. The best results of different sub-structures are denoted as bold in each column. $\dagger$ and $\ddagger$ represents the winner and runner up solutions in MM-WHS2017 challenge, respectively.}
	\label{tab:MORE_MMWHS_CHALLENGE}
	\setlength{\tabcolsep}{2mm} % 此处将表格按照页面宽度调整	
	\begin{adjustbox}{max width=\linewidth}
	\begin{tabular}{llll}
		\toprule 
		Methods & DSC & Jaccard  & HD $(\mathrm{mm})$ \\
		\hline 
		\cite{payer2017multi}$\dagger$ & $\textbf{0.908}$ & $\textbf{0.832}$  & $25.242 $ \\
		\cite{wang2017automatic2}$\ddagger$ & $0.894$ & $0.810 $  & $31.146 $ \\
		\cite{yang20173d} & $0.890$ & $0.805$  & $29.006$  \\
		\cite{yang2017hybrid} & $0.886$ & $0.798 $  & $41.974$  \\
		\cite{mortazi2017multi} & $0.879 $ & $0.792$  & $28.481 $  \\
		\cite{tong20173d} & $0.849 $ & $0.742$  & $44.880 $  \\
		\hline
		\cite{li2020dual} & $0.838 $ & $0.742 $ & $34.634 $  \\
		\cite{habijan2021whole} & $0.904 $ & $0.822$ & \textbf{15.362}  \\
		Ours(CLDL) & $0.905 $ & $0.831 $ & $16.254$  \\
		\bottomrule
	\end{tabular}
	\end{adjustbox}
\end{table}
%\begin{figure*}
%	\centering
%	\includegraphics[height=7.212cm,width=16cm]{images/mmwhs_rendering.png}
%	\caption[]{Examples of the segmentation results generated by the proposed CLDL on MM-WHS2017 testing set in 3D views and its associated DSC score. } 
%	\label{fig:mmwhs_rendering}
%\end{figure*} 
\subsection{Quantitative and Qualitative Evaluation Shows Superiority Over State-of-The-Art Methods}
The proposed CLDL method demonstrates superior performance compared to many state-of-the-art methods in both tasks. Specifically, we compare the proposed method with 3D UNet \cite{cciccek20163d}, V-Net \cite{milletari2016v}, \cite{li2019multi}, \cite{hua2018multimodal} and  \cite{chandra2018context} in brain tumor segmentation. Similarly, we compare 3D UNet, V-Net, \cite{yang2017hybrid} and \cite{ye2019multi} in whole heart segmentation. We first consider five-fold cross-validation using training data of BraTS2018 and MM-WHS2017, respectively. In these cross-validation experiments, we consider the CLDL with the optimum configurations. As is illustrated in Table \ref{tab:BRATS_training} and Table \ref{tab:cross_valiation_MMWHS}, our CLDL outperforms the state-of-the-art methods on all metrics in both BraTS2018 and MMWHS2017 datasets. The DSC metric for whole tumor, enhancing tumor and tumor core is 0.920,0.789 and 0.891, which improves the runner-up methods for $0.88\%, 2.60\%$, and $3.01\%$, respectively. The hausdorff95 metric of the CLDL are 4.217, 3.474 and 6.432 for whole tumor, enhancing tumor and tumor core, which are much better than the runner-up methods. In addition, our CLDL also improves the WHS segmentation on DSC and Jaccard metrics for $1.58\% $and $1.48\%$, and decreases the  HD metric for $4.81\%$.

We further evaluate the segmentation performance on the BraTS2018 and MMWHS2017 validation sets, where the quantitative results are generated from the online evaluation platform (BraTS2018) or the evaluation tools provided by the organizer (MMWHS2017). Table \ref{tab:SOTA_BRATS} demonstrates that our method achieves Dice score and HD of 0.808 and 2.991 for the enhancing tumor in brain tumor segmentation task, which improves the performance by 3.09$\%$ and 14.78$\%$ compared to the runner-up segmentation result, respectively. Besides, we also provide qualitative results on the training dataset in Fig. \ref{fig:other_methods_brats}. From Fig. \ref{fig:other_methods_brats}, we observe that our proposed CLDL can segment the tumor and its sub-structures more accurately than other methods, especially at the boundaries of different sub-structures. Table \ref{tab:SOTA_MMWHS} shows that the proposed method obtained the Dice, Jaccard, and HD value of 0.905, 0.830, and 16.255 for the WHS, respectively. These results are 1.23$\%$, 1.84$\%$, and 5.31$\%$ higher than the runner-up method, demonstrating that the proposed CLDL is superior to the state-of-the-art methods for segmenting whole heart structures. Fig. \ref{fig:other_methods_mmwhs} illustrates the qualitative results of different methods and their ground-truth for whole heart segmentation. We found that the segmentation of the proposed CLDL matches the ground-truth pretty well, while other methods are inferior to our approach and suffer from lots of flaws such as holes, false negatives, confusions among substructures, discontinuous boundaries, etc. This further proves the advantages of the proposed CLDL.  

Moreover, we compare the proposed approach with state-of-the-art methods in both challenges (the BraTS2018 and MM-WHS2017 challenges) and methods in recently published papers that tested on those two benchmarks. Table \ref{tab:MORE_BRATS_CHELLEGE} and Table \ref{tab:MORE_MMWHS_CHALLENGE} represent the results for the BraTS2018 challenge and MM-WHS2017 challenge, respectively. In Table \ref{tab:MORE_BRATS_CHELLEGE}, we observe that the proposed method achieves the best Dice for the whole tumor, even outperforming the methods with ensembling. We obtain state-of-the-art performance on other structures. In addition, our method outperforms all the single prediction methods on the HD metric of enhancing tumors, which further proves the effectiveness of our method. It is noted that the BraTS2018 winner solution proposed by \cite{myronenko20183d} achieves the best results on several metrics. They add extra branches which utilize an auto-encoder to regularize the training process by reconstructing the input image. This significantly improves the segmentation performance. However, this substantially increases the model complexity. In our proposed CLDL, we utilize the 3D U-Net framework and add regularization by leveraging the label distribution supervisions, which is more memory-efficient compared to the method with auto-encoder regularization. Table \ref{tab:MORE_MMWHS_CHALLENGE} illustrates that the proposed CLDL achieves state-of-the-art performance on the MM-WHS2017 benchmark. Our method is slightly inferior to the winner's solution proposed by \cite{payer2017multi} in terms of the Dice and Jaccard metric. However, the proposed method achieves much better results on Hausdorff distance compared to the winner solution. Those performance improvements are mainly attributed to the boundary refinement operation in the proposed PPM module. 
\begin{figure*}
	\centering
	\includegraphics[height=9.539cm,width=16.2cm]{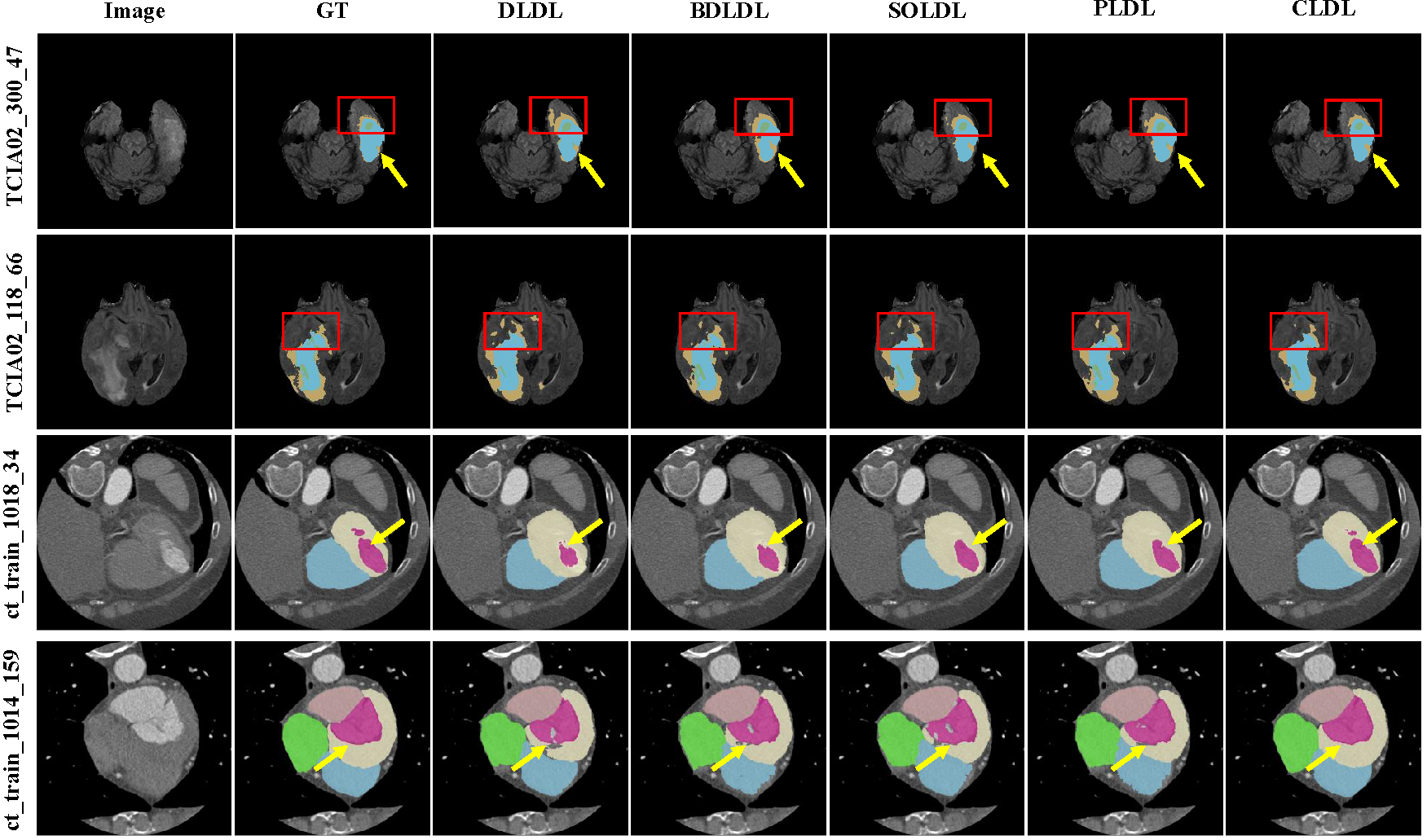}
	\caption[]{The qualitative evaluation demonstrates the visual superiority of the proposed CLDL on both BraTS2018 and MM-WHS2017 training set compared to the existing LDL-based segmentation methods.}
	\label{fig:LDL-based_seg}
\end{figure*} 
\begin{table*}
	\centering	
	\caption{Quantitative results of several LDL-based segmentation methods on BraTS2018 validation set and MM-WHS2017 testing set. Bold text denotes the best result for that column.}	
	\label{tab:LDL-based_seg}
	\setlength{\tabcolsep}{1.1mm} % 此处将表格按照页面宽度调整		
	{\begin{adjustbox}{max width=\linewidth}\begin{tabular}[]{lcccccccccc}			
			%\toprule
			\hline
			\multirow{3}{*}{Methods} &\multicolumn{6}{c}{BraTS2018} &\multicolumn{3}{c}{MM-WHS2017} \\
			\cline{2-10}
			& \multicolumn{3}{c}{DSC} & \multicolumn{3}{c}{Hausdorff95(mm)} &\multirow{2}{*}{DSC} &\multirow{2}{*}{Jaccard} &\multirow{2}{*}{HD(mm)} \\
			\cline{2-7}
			& ET& WT & TC &ET  &WT  &TC&&&  \\		
			\hline		
			DLDL \cite{gao2017deep} &0.712 &0.873 & 0.785 & 5.428 &6.514 &9.642 &0.852	&0.772	&24.632\\
			BDLDL \cite{zheng2021uncertainty} &0.734 &0.886 &0.790 & 5.313&5.231 &8.426&0.875	&0.796	&22.415\\			
			SOLDL\cite{zhou2022superpixel} &0.752 &0.900 &0.813 & 4.462&4.824 &7.804 &0.891	&0.807	&20.643\\
			PLDL\cite{wu2019label}  &0.747	&0.895 &0.804	&4.627	&5.382	&8.035&0.886	&0.798	&21.748\\	
			%			Ours (CLDL)  &\textbf{0.809}	&\textbf{0.912}	&\textbf{0.836}	&\textbf{2.977}	&\textbf{4.616}	&\textbf{7.345}& \textbf{0.909}  & \textbf{0.832} & \textbf{16.124}  \\	
			Ours (CLDL)  &\textbf{0.808}	&\textbf{0.910}	&\textbf{0.835}	&\textbf{2.991}	&\textbf{4.624}	&\textbf{7.356}& \textbf{0.905}  & \textbf{0.831} & \textbf{16.254}  \\	
			%\bottomrule	
			\hline		
	\end{tabular}\end{adjustbox}}			
\end{table*}
\subsection{The Comparison over Existing LDL-based Segmentation Method Demonstrates the Advantages of the Proposed CLDL}
The experimental results demonstrate that the CLDL improves the existing LDL-based segmentation methods and achieves superior segmentation performance in both datasets. Table. \ref{tab:LDL-based_seg} illustrates the quantitative comparison results of four state-of-the-art LDL-based methods. It demonstrates that the proposed CLDL outperforms all four LDL-based segmentation methods in both datasets. The performance improvement further proves the effectiveness of the proposed CLDL for better distribution learning in segmentation tasks. In addition, we also perform qualitative evaluations to demonstrate the superiority of the proposed CLDL. Fig. \ref{fig:LDL-based_seg} shows the qualitative comparison between the CLDL and other LDL-based methods. It demonstrates that the CLDL achieves finer segmentation quality with higher accuracy on the boundaries of different substructures and fewer false-positive results. For brain tumor segmentation, as is shown in the red box of rows 1-2 in Fig.\ref{fig:LDL-based_seg}, the proposed CLDL can accurately segment brain tumor substructures with excellent consistency. At the same time, the existing LDL-based segmentation methods demonstrate different kinds of defects, such as false positives and inconsistent boundaries. For the whole heart segmentation task, as is shown in the region pointed by the yellow arrow in rows 3-4 in Fig. \ref{fig:LDL-based_seg}, there are many mis-segmented results in the boundary region between different substructures. This is because of the ignorance of the imbalanced label distributions. Our CLDL can accurately segment the boundaries by effectively resolving the label distribution imbalance problem.
\begin{table*}
	\centering	
	\caption{Experiment results of different loss combinations demonstrates the superiority of mixed loss functions in the proposed CLDL. Bold text denotes the best result for that column.}	
	\label{tab:loss_function_test}
	\setlength{\tabcolsep}{1.1mm} % 此处将表格按照页面宽度调整		
	{\begin{adjustbox}{max width=\linewidth}\begin{tabular}[]{lcccccccccccccc}			
			%\toprule
			\hline
			 \multicolumn{5}{c}{Loss Functions} &\multicolumn{6}{c}{BraTS2018} &\multicolumn{3}{c}{MM-WHS2017} \\
			\cline{1-14}
			\multicolumn{2}{c}{r=1,2,3} &\multicolumn{3}{c}{r=4} &\multicolumn{3}{c}{DSC} & \multicolumn{3}{c}{Hausdorff95(mm)} &\multirow{2}{*}{DSC} &\multirow{2}{*}{Jaccard} &\multirow{2}{*}{HD(mm)} \\
			\cline{1-11}
			$\mathcal{L}_{wce}$&$\mathcal{L}_{K L}$&$\mathcal{L}_{K L}$&$\mathcal{L}_{wce}$&$\mathcal{L}_{dc}$& ET& WT & TC &ET  &WT  &TC&&&  \\		
			\hline		
			&$\checkmark$&$\checkmark$&& &0.770&0.895&0.828&3.893&5.168&7.233&0.885&0.803&17.336
			\\
			&$\checkmark$&&$\checkmark$& &0.774&0.906&0.835&3.779&5.034&7.276&0.894&0.815&17.748
			\\			
			&$\checkmark$&&$\checkmark$&$\checkmark$ &\textbf{0.808}	&\textbf{0.910}	&\textbf{0.835}	&\textbf{2.991}	&\textbf{4.624}	&\textbf{7.356}& \textbf{0.905}  & \textbf{0.831} & \textbf{16.254}  \\
			$\checkmark$&&&$\checkmark$&$\checkmark$ 	&0.767&0.902&0.811&3.304&5.677&7.947 &0.895&0.820&18.372
			\\	
			$\checkmark$&$\checkmark$&&$\checkmark$&$\checkmark$&0.793&0.904&0.833&3.281&5.809&7.480&0.903&0.829&16.522
			 \\
			$\checkmark$&$\checkmark$&$\checkmark$&$\checkmark$&$\checkmark$ &0.787&0.903&0.821&3.639&4.781&7.542&0.901&0.827&16.591
			\\			
			%\bottomrule	
			 
			\hline		
	\end{tabular}\end{adjustbox}}			
\end{table*}
\subsection{Comparison of different loss combinations demonstrates the superiority of the mixed loss functions}
The ablation experiment results of different loss combinations show the advantages of the proposed mixed loss functions. According to the mixed loss functions proposed in Sec. \ref{subsec:mlf},we tested the weighted cross-entropy loss and KL-divergency loss in the first three stages and the weighted cross-entropy loss, Dice loss, and KL-divergency loss in the last stage. Table \ref{tab:loss_function_test} illustrates the ablation experiment results of different loss combinations. It shows that simply utilizing the KL-divergency loss in all stages achieves relatively poor results in both BraTS2018 and MM-WHS2017 datasets. This is because of the objective mismatch between minimizing the distance of distributions and maximizing the segmentation accuracy in the LDL-based segmentation task, thus leading to the deviation toward the direction of better segmentation performance. By replacing the KL-divergency loss in the last stage with segmentation-based losses (such as weighted cross-entropy loss and Dice loss), the segmentation performance has been greatly improved in both datasets (An improvement of mean DSC from 0.830 to 0.851 for BraTS2018 and from 0.885 to 0.905 for MM-WHS2017). This performance improvement mainly attributes to the mixed loss functions, which combine the distribution and segmentation losses. Furthermore, the segmentation performance obtains additional gain by adding the region-based Dice loss. In addition, we also test replacing or adding weighted cross-entropy loss in the first three stages; it turns out that both changes have demonstrated performance degradation in both datasets. This is because when the weighted cross-entropy loss is applied to label distribution learning tasks, it assigns small weights for the voxels in the class interior regions, while much greater weights for the boundary voxels, thus the overall loss function would have limited supervision for the class interior regions and further deteriorate the final segmentation performance.

\subsection{Discussion of the class imbalance and label distribution imbalance}

Our work studies a new data imbalance problem (label distribution imbalance) in LDL-based segmentation tasks. The label distribution imbalance problem has never been explored, even though many recent works study the class imbalance problem. The main differences between these two problems are as follows:
	
(1) Different sources. The class imbalance comes from the varied frequency of occurrence for different classes of the samples in the dataset. However, the label distribution imbalance originates from the label distribution construction process and exists even when the model is trained on a class-balanced dataset.

(2) Different imbalanced objects. The imbalance for class imbalance problem lies in different 'classes', for example, the '[C1, C2, C3, C4]' in Fig.\ref{fig:idea_intro}. The imbalance objects are stable once the dataset is given, e.g., four classes in BraTS2018. However, the imbalance for label distribution lies in different 'label distributions.' e.g., the '[Dist1, Dist2,…,DistN]' in Fig.\ref{fig:idea_intro}. The imbalance objects are variable and can differ with different label distribution construction methods even in the same dataset.

The discrepancies between the two imbalance problems make it challenging for  existing class-imbalanced methods to effectively address the label distribution imbalance problem. As a pioneer work, the proposed method first studied the label distribution imbalance problem and resolved it by combining label distribution learning and curriculum learning. Our work will help to push the field forward and pave its way for even better applications.

\section {Conclusion}\label{sec:conclusion}
In this paper, we propose the CLDL framework to effectively alleviates the label distribution imbalance problem in LDL-based segmentation. The proposed CLDL provides a new label distribution construction method to improve the imbalanced model learning by leveraging region frequency statistics in segmentation labels. Besides, the proposed CLDL designs a novel learning curriculum to enable easy-to-hard learning in LDL-based segmentation by decomposing the segmentation task into multiple label distribution estimation tasks. Moreover, the CLDL proposes a PPM module to effectively connect easy and hard learning stages based on the distribution and boundary priors generated from easier stages.
Finally, we conducted extensive experiments on two widely-used public datasets to evaluate the effectiveness of the proposed CLDL. The experimental results demonstrate that the proposed method obtained superior segmentation performance than many state-of-the-art methods. 

%\appendix
\section*{Conflict of Interest}
The authors declare no conflict of interest.

%use section* for acknowledgment
\section*{Acknowledgment}
We thank the BRATS and MICCAI MM-WHS challenge for providing the benchmark dataset.   

\section*{Funding information}
This work was supported by the National Natural Science Foundation of China under Grant 62001144 and 62001141, and by Science and Technology Innovation Committee of Shenzhen Municipality under Grant JCYJ20210324131800002 and RCBS20210609103820029.

\bibliographystyle{elsarticle-harv}\biboptions{authoryear}
\bibliography{reference/reference}

\end{document}